\documentclass{IEEEtaes}

\usepackage{url}
\usepackage{graphicx}
\usepackage{amsmath}
\usepackage{amssymb}
\usepackage{array}
\usepackage{booktabs}
\usepackage{longtable}
\usepackage{tabularx}
\usepackage{multirow}
\usepackage{calc}
\usepackage{float}
\usepackage{placeins}
\usepackage{soul,xcolor} 
\sethlcolor{yellow}  
\usepackage[none]{hyphenat}
\usepackage{needspace}
\usepackage{changepage}
\usepackage{ragged2e}
\usepackage{needspace}
\usepackage{caption}
\usepackage{tikz}
\usetikzlibrary{arrows.meta,calc,positioning,fit,patterns,shapes,shadows,matrix,decorations.pathmorphing,decorations.markings,decorations.pathreplacing,intersections}
\makeatletter
\pretocmd{\bibitem}{\Needspace{2\baselineskip}}{}{}
\makeatother
\usepackage{xr}
\usepackage[utf8]{inputenc}
\usepackage[T1]{fontenc}
\usepackage{graphicx}
\usepackage{amsmath}
\usepackage{amssymb}
\usepackage{booktabs}
\usepackage{xcolor}
\usepackage{siunitx}
\usepackage{array}
\usepackage{adjustbox}
\usepackage{url}
\usepackage{cleveref}
\crefname{figure}{Fig.}{Figs.}
\Crefname{figure}{Fig.}{Figs.}
\graphicspath{{fig/}}

\makeatletter
\def\p@subsection{\thesection-}
\makeatother

\usepackage{caption}
\newcommand{\flowstage}[3]{%
	\textbf{#1}\\[2pt]
	#2\\[2pt]
	{\tiny\textit{#3}}%
}
\newcommand{\tablefontsize}{\footnotesize}

\usepackage{longtable}
\usepackage{array}
\usepackage{booktabs}

\newenvironment{tabitemize}
{\begin{itemize}[
		leftmargin=*,
		nosep,
		topsep=0pt,
		partopsep=0pt
		]}
	{\end{itemize}}

\begin{document}
	\bstctlcite{BSTcontrol}
	
\title{From AI/machine learning to governed action: a data- driven microservice-based architecture for cognitive agentic digital twins}

\author{ERIC GUIFFO KAIGOM}
\affil{Frankfurt University of Applied Sciences, Frankfurt am Main, Germany}

This manuscript has been accepted at \textit{Interdiscipline}

\corresp{{\itshape (Corresponding author: Eric G. Kaigom, e-mail: kaigom@fra-uas.de)}}

\authoraddress{This article has been published in Interdiscipline with the following DOI: 10.55092/interdiscipline20260005 ).
}

\maketitle

\begin{abstract}
Digital twins (DTs) are increasingly extended with Artificial Intelligence/Machine Learning (AI/ML). A core objective being pursued using these smart DTs is to enable prediction, adaptation, and decision making in societal, industrial, and environmental applications. However, intelligence is still commonly implemented as an added model function instead of an architectural property. As a consequence, the transition from smart capabilities, such as learning and reasoning, to governable action remains insufficiently explored. This paper introduces the Cognitive Agentic Digital Twin (caDT) as an actionable and governed extension of smart DTs. AI/ML capabilities are translated into a six-layer architecture, reusable structures for DT design, and runtime engines based on microservices. Within the proposed architectural framework, in which design patterns are leveraged to organize and deploy AI/ML capabilities in a governed manner, operational grounding, contextual interpretation, and decision composition are kept distinct but connected. Explicit evidence and decision flows are enabled to this end. Action release is qualified through compliance factors: evidence validity, confidence, operational feasibility, and execution permission. The integrated workflow is demonstrated through an application-driven robotic inspection. An assurance-driven ablation across 25 evaluations of candidate actions is conducted. A reduction in the rate of releases of inadmissible actions from 100\% to 22.22\% is observed. Actionability is reframed by the caDT as a capacity for governed autonomy. An architectural basis is provided for enabling collective intelligence across socio-technical ecosystems.
\end{abstract}

\begin{IEEEkeywords}
{intelligent robotics} and automation; digital twin; artificial intelligence$\slash$machine learning;  collective intelligence; governed system autonomy; extended agentic system intelligence (EASI)
\end{IEEEkeywords}

\section{Introduction}
\label{sec:intro}

Current digital twin (DT) developments increasingly decompose physical surrogates of DTs into dedicated {functional services. These services capture selected properties relevant to an application and can be combined to improve scalability, resolution, and model accuracy.} This trajectory is supported by the modular microservice paradigm that enables isolation, decentralization, and portability~\cite{bellavista2023requirements,damjanovic2019open,hribernik2021autonomous}. Modularity and composability offer the structural basis for embedding {Artificial Intelligence/Machine Learning (AI/ML)}-enabled capabilities into DTs and align with goal-oriented design. In this case, DTs can adapt and evolve across operational contexts~\cite{bellavista2023requirements}. 

\begin{figure*}[t]
	\centerline{\includegraphics[width=1.97\columnwidth]{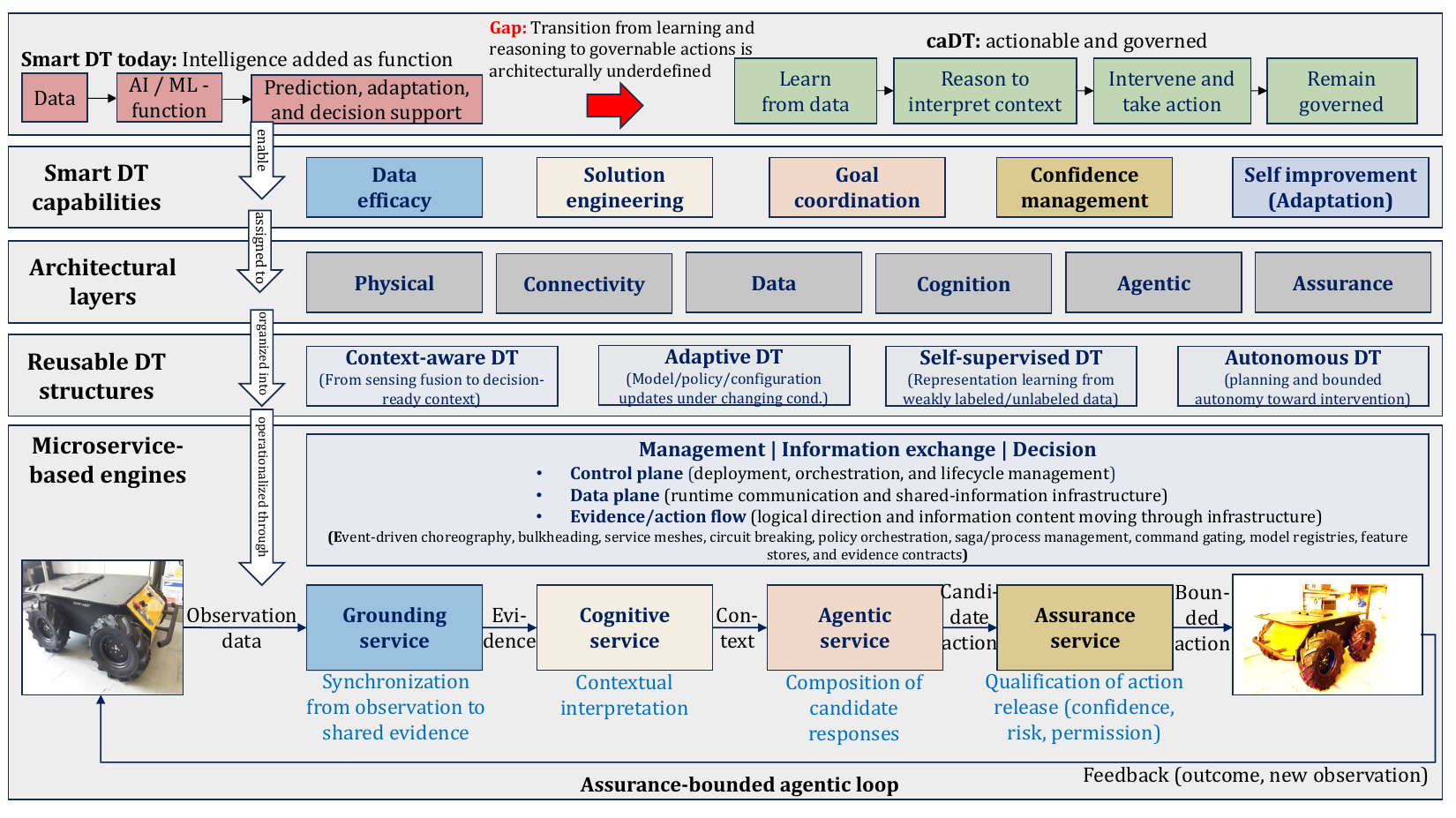}}
	\caption{Conceptual transition from a traditional smart DT equipped with AI/ML capabilities {to governed caDTs that are actionable and can support collective intelligence. The transition} is done through layered functions, reusable DT structures, as well as their implementation and operationalization based on microservices. The mappings are {recommended} and non-exclusive architectural relationships that can be adapted to specific requirements of applications.}
	\label{fig:overvbiew}
\end{figure*}

Nevertheless, modularity and composability alone cannot explain how DTs become intelligent or agentic, \textit{i.e.}, capable of interpreting, reasoning, and initiating bounded actions. {Software development of DTs mainly addresses interfaces, deployment, and manageability~\cite{bellavista2023requirements,hribernik2021autonomous}. AI/ML capabilities, in} contrast, provide mechanisms for prediction, uncertainty estimation, and representation learning for task and even world understanding. Policy refinement adds a further mechanism for self-assessment in multimodal interaction with the environment and adaptive behavior. However, the architectural connection between AI/ML capabilities to interpret, make decision and bounded actions, while operational grounding, execution authority, and accountability are preserved, is still underdeveloped, as highlighted in Figure~\ref{fig:overvbiew}. 

As can be seen in the bottom-left part of Figure~\ref{fig:overvbiew}, the separation of the generation of candidate actions
from execution authority is a 
constraint for the architectural transition. This is because actions that affect the physical system must satisfy the Assurance
contract before release. However, current approaches for developing DTs rarely specify how observed data and AI/ML-enabled
capabilities that leverage these data are transformed into goal-oriented behavior that remains governable and actionable~\cite{martinelli2024smart}. 

This paper addresses this {gap.} It introduces a framework that translates AI/ML capabilities into an architecture for governed cognitive and agentic DTs {(caDTs).} The framework links data exposure, latent representation learning, and confidence-aware prediction of potential consequences of actions~\mbox{\cite{garrido2026learning,maes2026leworldmodel,wang2026temporal,zhang2026hierarchical,klindt2026does}}. {It further connects} these mechanisms to self-supervision, adaptation, and bounded action, as shown in Figure~\ref{fig:overvbiew}. 
These capabilities are structured as functional layers in which action release is governed by the Assurance {Layer.} Compliance with the assurance contract is assessed based on evidence validity, {confidence, operational feasibility, and execution permission. This list of compliance aspects is {not~exhaustive.}}

Within the translation framework, four design structures are defined. Context-aware and adaptive DTs address grounding and adaptation. Context-aware DTs provide situational grounding, while adaptive DTs support model and policy adjustment. Self-supervised and autonomous DTs respectively address learning and bounded action. That is, self-supervised DTs enable transferable learning from sparse or unlabeled data, while autonomous DTs extend this pathway toward controlled intervention. Each structure addresses a distinct architectural role in transforming data-driven knowledge into governed intervention and clarifies how AI/ML-enabled capabilities can operate under uncertainty and data sparsity inherent to real-world applications. 

\begin{figure*}[t]
	\centerline{\includegraphics[width=1.99\columnwidth]{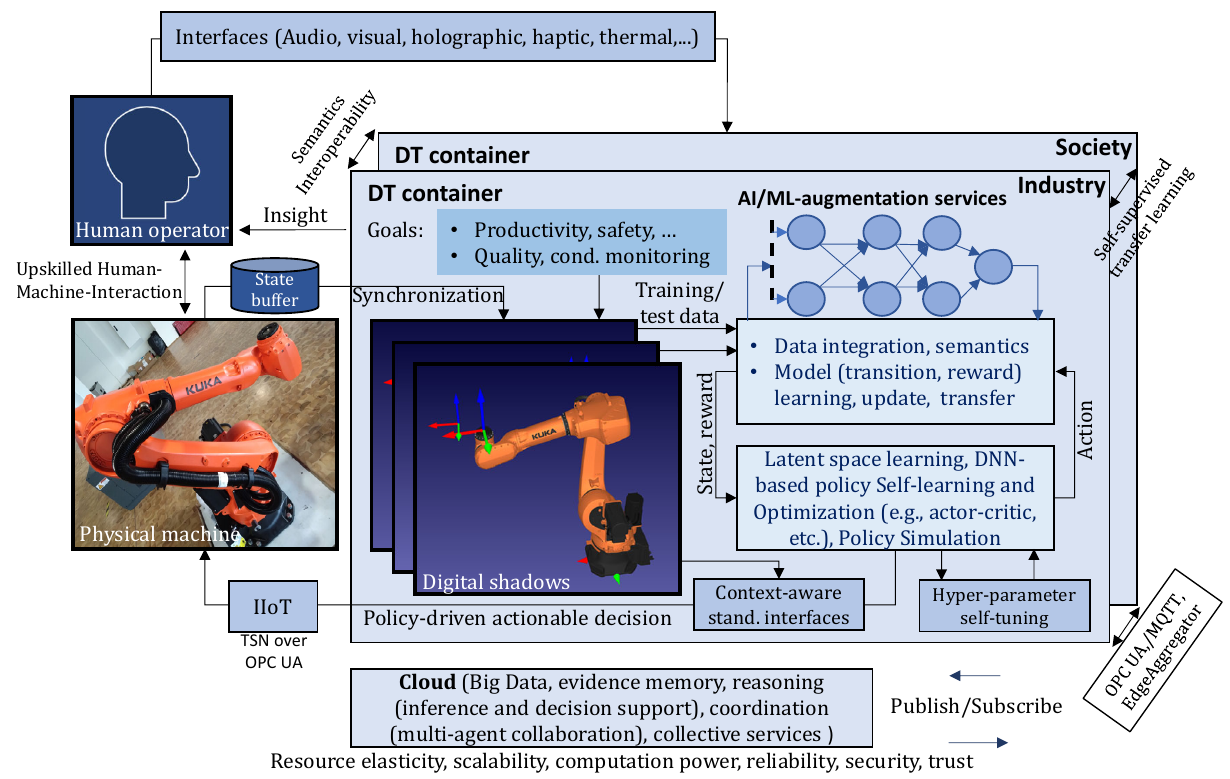}}
	\caption{{Edge-to-cloud evidence flow for the edge-side DT intelligence layer. DT containers implement local smart DT functions as containerized microservices.} These containers maintain states synchronized in real-time with those of physical assets through {Open Platform Communications Unified Architecture (OPC UA)} as structured industrial information. An edge aggregator publishes selected caDT-compatible {evidence through {Message Queuing Telemetry Transport (MQTT)} to cloud-side services.} The pattern combines industrial interoperability with loose coupling and event-driven distribution.}
	\label{fig:sDT}
\end{figure*}

In this regard, caDTs can be understood as governed digital agents which are anchored in the state {of their physical counterparts, as depicted in Figure~\ref{fig:sDT}. The synchronized state and lifecycle continuity of caDTs maintain the connection to the physical surrogate. The Cognitive Layer enables interpretation, learning, and reasoning. The agentic layer supports task planning and actions bounded by constraints. Here, agency refers to the ability of the caDT to reason about goals, compose responses, and initiate actions selected within defined operational constraints. The assurance layer qualifies these actions and ensures accountability. In other words, it defines the decision authority of the caDT, specifies when} qualified executions are permitted, and defines when escalations or human interventions are required. An essential role is played by this distinction. Whereas generic agents may act in purely digital environments, caDTs remain anchored in the state, constraints, and goals of socio-technical entities. A basis for collective intelligence is thus provided by the combination of operational grounding, coordinated decision making, and governed action release~\cite{hasan2026integrating}.

The contribution of this paper is threefold. First, caDTs are positioned as a governed architectural extension of smart DTs, integrating cognitive skills, agentic decision making, and governed release {of actions by means of an Assurance {Layer.} Second, underlying AI/ML-enabled capabilities are} translated into four reusable structures for DT design. These are represented by context-aware, adaptive, self-supervised, and autonomous DTs. Third, operational evidence, contextual interpretation, decision composition, and action qualification are connected through a microservice-based architectural design with traceable evidence and decision flows. An architectural basis for the translation of AI/ML-enabled DT capabilities into governed cognitive and agentic behavior is provided by these contributions. 

\section{Related Work}
\label{sec:related}

A targeted review of DT architectures, mechanisms enabled by AI/ML-enabled, and application-specific {implementations is presented in this section. Studies are selected for their relevance to architectural} design, learning, decision-making, and governed action. The review focuses on the identification of design principles and integration gaps. However, exhaustive coverage is not claimed by the review in this~paper.

Prior contributions that are relevant to caDT development can be organized into three main paths. These are reference architectures, AI/ML-enabled mechanisms, and domain-specific DT implementations. These developments provide important advances. However, their limited integration into reusable design structures persists and they do not yet indicate how modular DT software can be organized into governable agency in a unified way.

\begin{table*}[t]
	\centering
	\caption{Architectural positioning of caDT against
		representative DT approaches.}
	\label{tab:cadt_novelty_comparison}
	
	\renewcommand{\arraystretch}{1.15}
	\setlength{\tabcolsep}{4pt}
	
	\begin{tabularx}{\textwidth}{
			>{\raggedright\arraybackslash}p{0.14\textwidth}
			>{\raggedright\arraybackslash}p{0.20\textwidth}
			>{\raggedright\arraybackslash}p{0.22\textwidth}
			>{\raggedright\arraybackslash}p{0.20\textwidth}
			>{\raggedright\arraybackslash}X}
		\toprule
		\textbf{Reference} &
		\textbf{Main contribution} &
		\textbf{Reusable DT structures} &
		\textbf{Runtime integration} &
		\textbf{Action-release governance} \\
		\midrule
		
		\cite{hribernik2021autonomous} &
		Autonomous, adaptive, and context-aware DT roadmap. &
		Three structures addressed; self-supervision not explicit. &
		Conceptual roadmap. &
		No explicit action-release contract. \\
		
		\cite{zheng2022emergence} &
		Cognitive DT reference architecture. &
		Related capabilities; no unified four-structure organization. &
		Semantic integration and lifecycle cognition. &
		Governing rules; no dedicated release contract identified. \\
		
		\cite{bellavista2023requirements} &
		Reusable microservice design patterns. &
		Three explicit structures; self-supervision not explicit. &
		Distributed autonomy, adaptation, and orchestration. &
		Accountability and control; no explicit release contract. \\
		
		\cite{ogunsakin2023towards} &
		Adaptive DT architecture. &
		Adaptation central; no unified four-structure organization. &
		Simulation, optimization, and coordination. &
		Optimization constraints; no separate Assurance gate identified. \\
		
		\cite{martinelli2024smart} &
		Hierarchical, AI-augmented DT architecture. &
		Related capabilities; no unified four-structure organization. &
		Composition, augmentation, and physical action interfaces. &
		Action validation and feasibility checks. \\
		
		Proposed caDT &
		Governed cognitive-agentic DT architecture. &
		Four integrated reusable structures:
		context-aware, adaptive, self-supervised, and autonomous. &
		Grounding, Cognitive, Agentic, and Assurance Engines. &
		Explicit contract driven by evidence validity, confidence, feasibility, and permission. \\
		
		\bottomrule
	\end{tabularx}
\end{table*}

The contribution in~\cite{martinelli2024smart} proposes an architecture of DTs for industrial environments. This system {design is hierarchical and based on the adapter principle. Physical and digital interfaces, DT cores}, augmentation functions, and composed DTs are employed to achieve a representation of heterogeneous {assets and support application interaction. Although the logic proposed to structure DTs is important}, the considered mechanisms are not recast as reusable microservice design patterns for cognitive and agentic reasoning, service orchestration, and assurance-constrained action. In~\cite{zheng2022emergence}, a reference design for cognitive DTs is derived. This is realized through the combination of the Reference Architectural Model Industrie 4.0 (RAMI 4.0) with established DT frameworks. Lifecycle phases, system hierarchy levels, and functional layers are integrated into the proposed model~\cite{zheng2022emergence}. Though the scope being considered is broad, the approach does not specify the software structures required to host, coordinate, and govern the abilities associated with DTs as discussed in~\cite{hribernik2021autonomous}. 

{The contribution in~\cite{ogunsakin2023towards} has addressed the development of architectures for adaptive DTs. This work emphasizes simulation in real time, optimization at run time, and adaptation. {These functions are introduced and presented as capabilities that are central for manufacturing systems that can be reconfigured.} Despite its operative usefulness, less attention has been placed on the role of AI/ML in representation learning, transfer, and decision support aware of confidence and assurance. Driver-aware} latent representations that preserve stable, driver-specific behavioral signatures for intelligent {transportation systems are learned by a Federated Driver Digital Twin in~\cite{khan2026federated}. Static behavioral components} can be disentangled from temporal dynamics through its {Stochastic Identity-Conditioned Generative Network Digital Twin (SIGNet-DT)} alternative, which is enabled by a driver model based on a hierarchical Conditional Variational Autoencoder (CVAE). 

Transfer learning is introduced in~\cite{maschler2021transfer} as an enabler of the intelligent DT. This is done by supporting cross-phase knowledge transfer, where AI algorithms are trained with data generated from DT simulations {and later adapted to the real asset with reduced data and training effort. Confidence-aware DTs are} developed in~\cite{isaku2025out} through the {Out-of-Distribution Detection in Self-Adaptive Robots with AI-powered DTs (ODiSAR)} approach. There, a Transformer (see, e.g.,~\cite{chen2025hat})-based DT combines state forecasting, reconstruction error, and Monte Carlo Dropout-based predictive variance to detect out-of-distribution behavior and support self-adaptation of robots. 

Complementary mechanisms related to cognitive, adaptive, and confidence-aware DTs are provided {by the aforementioned contributions. Included are representation learning, knowledge transfer, and uncertainty estimation for DTs. As such, DTs can capture essential features through task-agnostic} pre-training, such as entropy maximization~\cite{rajeswar2023mastering} or curiosity-driven Bayesian surprise in latent space~\cite{mazzaglia2022curiosity}. Self-supervised DTs can transform raw data into a form that is structured and renders relevant patterns easier to harness when labeled data are sparse or costly. In~\cite{rajeswar2023mastering}, it is shown that Deep Reinforcement Learning (DRL) without a fixed reward associated with the task is substantially more effective when combined with a latent model of the considered environment, a fine-tuning of parameters that is aware of the task, and a planning that is hybrid in imagination for the adaptation of downstream tasks. 

\begin{table*}[t]
	\centering
	\caption{Methodological traceability of the caDT
		architectural synthesis. Here, the focus is on how requirements are translated into architectural layers, design structures, and runtime mechanisms (see Figure~\ref{fig:overvbiew}). }
	\label{tab:methodology_traceability}
	
	\renewcommand{\arraystretch}{1.15}
	\setlength{\tabcolsep}{3pt}
	
	\begin{tabularx}{\textwidth}{
			l
			>{\raggedright\arraybackslash}p{0.30\textwidth}
			>{\raggedright\arraybackslash}p{0.30\textwidth}
			>{\raggedright\arraybackslash}X
		}
		\toprule
		\textbf{Step} &
		\textbf{Derivation principle} &
		\textbf{Selection criterion} &
		\textbf{Outcome} \\
		\midrule
		
		(1) Requirements &
		Synthesis of prior contributions \mbox{and limitations.} &
		Functional coverage of learning, reasoning,
		adaptation, and \mbox{governed action.} &
		Five capabilities. \\
		
		(2) Layer allocation &
		Grouping requirements by architectural concerns. &
		Separation and alignment \mbox{with requirements.} &
		Six layers. \\
		
		(3) Design structures &
		Combining complementary layer capabilities into reusable structures. &
		Coherence, reusability,
		and separation of concerns. &
		Four DT structures. \\
		
		(4) Runtime realization &
		Realizing architectural capabilities through executable runtime engines. &
		Modularity, interoperability,
		and governed action release. &
		Four engines. \\
		
		\bottomrule
	\end{tabularx}
\end{table*}

{Capturing the latent manifold associated with patterns in data can strengthen adaptive and} autonomous DTs by enabling policy improvement~\cite{sun2026latent,wagenmaker2025steering,xu2025learning}, uncertainty-aware exploration~\cite{wang2026latent,kolla2025adaptive}, and downstream decision-making~{\cite{ma2026gaussian,zhang2026thinkjepa,du2026enabling}.} Downstream performance can be improved by a pre-training aware of diversity~\cite{lee2023beyond}. Learning, reuse, and adaptation capabilities that weakly rely on a potential intervention of humans are accelerated in~\cite{martinelli2024smart,rajeswar2023mastering} by taking advantage of fine-tuning {tasks.} Even when enabling capabilities for DTs are provided by previously-mentioned learning mechanisms, their architectural integration into governed decision making is not specified.

{AI/ML-enabled DTs have been investigated in several application contexts. A DT framework for gas-turbine combined-cycle control loops is proposed in~\cite{hwang2026autonomous}, where DRL- and agent-based} controllers are compared with proportional-integral control to support autonomous control behavior {in energy systems. A Long Short-Term Memory (LSTM)-based (see, e.g.,~\cite{li2025lithium}) DT forecasts hotel} Heating, Ventilation, and Air Conditioning (HVAC) energy consumption, while an Artificial Neural Network-Particle Swarm Optimization (ANN-PSO (see, e.g.,~\cite{liu2025less}))-driven control scheme determines {optimized setpoints for autonomous energy management in~\cite{wong2025improving}. To support predictive control and} energy-system operation, a DT-driven framework for intelligent energy-station control uses an Empirical Mode Decomposition-LSTM-Self-Distillation Sliding Prediction (EMD-LSTM-SDSP) model in~\cite{zhang2026data} to predict water-source heat-pump temperature dynamics with high accuracy. An estimation of the state of the physical surrogate, detection of abnormal behavior, and mitigation of its impact through a scheme based on actor-critic are achieved in~\cite{ali2023smart} by combining DRL with LSTM. A related DRL-based framework is proposed in~\cite{ruiz2021smart} for failure detection and avoidance in Zero-Defect-Manufacturing. Although previous works presented thus far reveal that learning-based DTs can support prediction, optimization, state estimation, and autonomous control, they are still largely application-specific. Furthermore, they fail to explain how such mechanisms can be organized into reusable structures for cognitive reasoning, agentic coordination, and assurance-constrained actionability (\textit{i.e.}, turning decisions into authorized executable interventions) in caDTs.

In~\cite{skobelev2023development}, Emergent Intelligence based on simulation models and expert knowledge is harnessed to {develop smart DTs for farming. Self-organization through multi-agent systems and openness through ontologies and knowledge bases are enabled by this intelligence. However, direct learning from experience may be considerably limited and self-improvement may be strongly restricted by expert rules which are hard-coded. In~\cite{hull2024modelling}, empirical and analytical models are combined with \mbox{{Convolutional Neural Network (CNN)}}} and LSTM to predict temperature in precision farming. Still, high-dimensional data handling, representation transfer, {and diversity-aware learning are not addressed within the scope of the proposed architecture. How smart DTs can combine domain models, expert knowledge, and AI/ML predictors for task-specific intelligence is shown by these examples.} However, many questions remain unanswered, especially about how experience-based learning, transferable representations, and self-improvement can be integrated into a caDT architecture that is, additionally, governed and accountable.

By contrast, the development of smart DTs is reframed in this paper as a pathway toward caDTs. AI/ML-enabled capabilities are turned by an architectural translation framework into DT design structures that are reusable, integrated runtime functions, and assurance-constrained execution patterns as a core contribution, as shown in Figure~\ref{fig:overvbiew} and Table~\ref{tab:cadt_novelty_comparison}. At the capability level, the framework introduces five skills driven by AI/ML functions. These capabilities are mapped to the six-layer architecture of the caDT (see Figure~\ref{fig:overvbiew}). Resulting functions are organized into four reusable DT structures that are operationalized by using four microservice-based engines. It is worth noting that the mapping is not one-to-one.

Action release is treated as an assurance-constrained execution problem. By extending~\cite{hribernik2021autonomous} with learning based on sparse data, reasoning aware of uncertainty, and intervention control, a route from smart DT capabilities to caDT architectures is defined by the proposed framework.

{To isolate the novelty of the contribution of this paper, Table~\ref{tab:cadt_novelty_comparison} contrasts five representative} architectures for DTs with the {proposed caDT. Their structural organization, runtime integration, and approaches to action-release governance are highlighted.} Although complementary aspects of DT intelligence, adaptation, and actionability are addressed by the contributions reviewed in Table~\ref{tab:cadt_novelty_comparison}, all four reusable DT design structures are consolidated by none of the reviewed architectures explicitly within a cognitive-agentic framework that specifies a dedicated Assurance-based {action-release contract. ML-derived evidence is connected by the proposed framework to candidate action qualification. Evidence validity, confidence, operational feasibility, and execution permission are introduced as compliance criteria to this end. This integration represents a central objective of the framework developed in the rest of this~paper.}
\section{Research methodology}
\label{sec:methodology}

\begin{table*}[h]
	\centering
	\caption{Operational traceability across the caDT {architecture.} Here, the focus is on reconstructing what happened during execution and why, including runtime information, reasoning, action selection, assurance decisions, and execution outcomes.}
	\label{tab:operational_traceability}
	
	\renewcommand{\arraystretch}{1.1}
	\setlength{\tabcolsep}{5pt}
	
	\begin{tabularx}{\textwidth}{
			>{\raggedright\arraybackslash}p{0.15\textwidth}
			>{\raggedright\arraybackslash}p{0.25\textwidth}
			>{\raggedright\arraybackslash}p{0.30\textwidth}
			>{\raggedright\arraybackslash}X
		}
		\toprule
		\textbf{Layer} &
		\textbf{Trace content} &
		\textbf{Recorded information} &
		\textbf{Reconstruction purpose} \\
		\midrule
		
		Cognitive &
		Reasoning and estimation &
		Inputs, models, inferred states, predictions &
		How information was interpreted. \\
		
		Agentic &
		Action selection &
		Candidate actions, constraints, selected actions &
		How actions were selected. \\
		
		Assurance &
		Action qualification &
		Evidence references, policies, verdicts,
		reason codes &
		Why actions were authorized or rejected. \\
		
		Data &
		Record persistence &
		Record IDs, provenance, timestamps, execution outcomes, links &
		How operations unfolded across layers. \\
		
		\bottomrule
	\end{tabularx}
\end{table*}

In this work, an architectural synthesis driven by requirements is adopted. This is done to realize a traceable design rationale for translating AI/ML-enabled
DT capabilities into governable system behavior, as summarized in Table~\ref{tab:methodology_traceability}.

Four steps are pursued to this end.
First, functional requirements are derived from limitations and complementary contributions. They are identified in the {related work. Second, architectural concerns are used to group these requirements and assign them to distinct responsibilities.} Third, reusable design structures are formulated to organize related functions into coherent architectural patterns while preserving separation of concerns. Fourth, implementation responsibilities are allocated to modular runtime components.

Complementary requirements for context awareness, adaptation, self-supervised learning, and autonomy are addressed by the four reusable structures for the design of DTs. Their associated runtime functions are organized into four engines with distinct responsibilities. These are Grounding for evidence acquisition and contextualization, Cognitive for interpretation and reasoning, Agentic for action selection, and Assurance for action qualification. Responsibilities are separated through this decomposition, while a cross-structure integration is supported. 

More specifically, the selection and organization of architectural elements are guided by four criteria: functional
coverage, separation of responsibilities, reusability,
and traceability from evidence {to action release. Here, traceability refers to two aspects respectively associated with architectural} choices and operational decisions. First, their justification (see Table~\ref{tab:methodology_traceability}). Second, their reconstruction {(see Table~\ref{tab:operational_traceability}). The resulting decomposition is a proposed design that is neither a unique nor an exhaustive architecture.} The operational feasibility of the proposed architecture is explored through an {application-driven demonstration.}

\section{Capabilities of smart DTs}

{Enabling learning, reasoning, adaptation, and governed action is necessary for the transition from smart DTs to caDTs. Five capabilities can support this endeavor. Besides the efficacy of data, solution engineering in the latent space, and coordination of goals, management of confidence and capability to self-improve are key drivers of this undertaking. Properties of the caDT, such as the layers of its design architecture, its design structures that can be reused, as well as modular services, are based on these~capabilities.}

However, DTs that build on models of entities they represent and are governed by {rules} are subject to {different challenges. These can be expressed in terms of difficulties in reliably detecting hidden} dependencies, rare state changes, or subtle patterns. Their current states can therefore be less dependable. An immediate consequence is that model updates as well as decision quality are also affected. Smart DTs address this issue through their support for useful evidence from data, transferable representations, coordinated solution paths, uncertainty-qualified decisions, and operational learning loops.

\subsection{Data efficacy}\label{dataefficiency}

Many factors around data influence the capability to learn useful features and achieve generalization, adaptation, and reliable decision support~\cite{gahlot2025uncertainty,brarda2025digital,heithoff2025application}. The goal is much more than simply increasing the amount of data. A decisive aspect that needs to be ensured is whether data improve diversity, relevance, and robustness, especially under distribution shifts. In this respect, strengthened foundation models that are pre-trained in an unsupervised way can support this goal. 

{In the Segment-Anything Model (SAM), for instance, a task-specific network head can be fine-tuned through transfer learning while most parameters remain frozen. This helps enhance generalization, prediction accuracy, and robustness in downstream tasks. Included are classification or \mbox{condition~monitoring~\cite{subramanian2023towards,guo2023ehr,zheng2025learning,radova2025fine,ayankoso2024hybrid}}}. Beyond task-specific fine-tuning, the pre-training stage can also benefit from the digital shadow~\cite{men2025interpretable,rupfle2025wind,fortuna2024natural}. It is not only a rule-based data interface, as is usually the case in Industry 4.0. Instead, it can also enrich available observations, compensate shifts of distributions, and generate in-distribution data required for critical scenarios~\cite{hammoud2024pretraining,pmlr-v238-deng24b}. {In this context, diversity understood as the reflection of meaningful variations {in data is useful}~\cite{hammoud2024pretraining}. Another mechanism is added by meta-learning through the capture of reusable} prior knowledge across tasks~\cite{zhou2024prior,wang2024spatial,wang2025few}. This simplifies the efficient adaptation to new tasks or domains from only a few examples instead of learning each task from scratch~\cite{vettoruzzo2024advances}. Data efficacy therefore supports domain adaptation and generalization. Smart DTs benefit most from data that remain close to a natural manifold of realistic statistics~\cite{poursaeed2021robustness}. Such data enable the training and refinement of mental models~\cite{rossmann2014mental} in the associated latent space (see Section~\ref{solutionEngineering})~\cite{kontolati2023learning}.

\begin{figure*}[t]
	
	\centerline{\includegraphics[width=1.99\columnwidth]{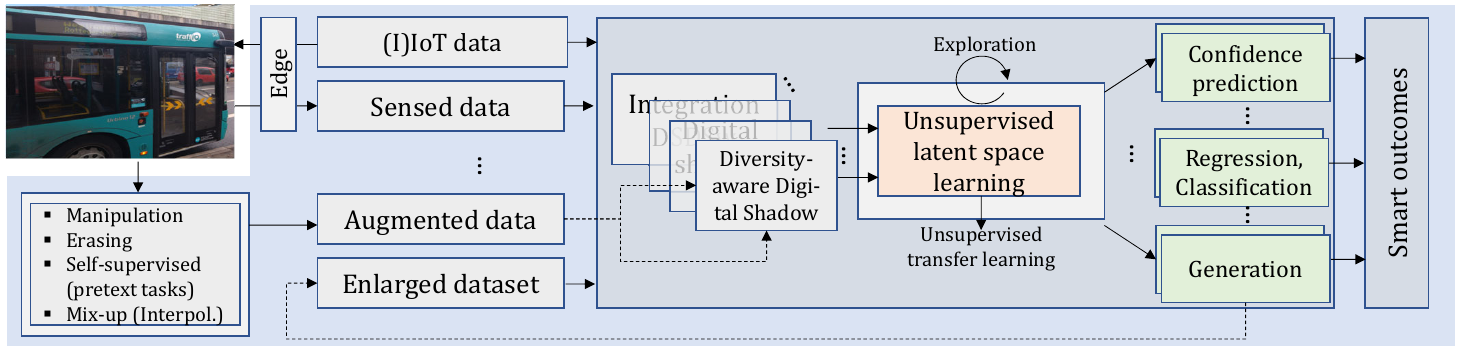}}
	
	\caption{{Controlled data efficacy}.}
	
	\label{fig:augm}
	
\end{figure*}

Data efficacy also depends on how the empirical training distribution is enlarged and diversified. Data enlargement may target the increase of the number of available samples. However, it does not necessarily {improve coverage of relevant operating regimes. Data augmentation is more targeted, as depicted in} Figure~\ref{fig:augm}. Compared with simple enlargement, augmentation creates variants of existing observations that are controlled. This can be realized through perturbations. Examples include noise injection, scaling, and cropping~\cite{zhong2025survey}. When these transformations remain physically as well as semantically plausible, they can locally widen the empirical distribution around known samples. The robustness to measurement noise and distribution shifts can be enhanced by this controlled extension~\cite{ahmad2025layermix}.

A central issue around data efficacy is therefore not only the quantity of data, as previously mentioned, but also the quality of the induced variation~\cite{zhong2025survey}. Arbitrary enlargement can lead to a distortion of the data manifold~\cite{wang2025augmentation,bi2025rethinking}, which may end up in a degradation of the generalization capability~\cite{sun2025pq,jiang2023domain}. An augmentation that preserves the manifold, in contrast, can expand the training basis along meaningful physical, operational, or semantic dimensions~\cite{liu2026positive,singh2026semantic}. In caDTs, {digital shadows can support expansions of distributions that are aware of diversity while preserving the underlying manifold.} Selecting or generating plausible variations around observed operating states is essential toward this end. Variational autoencoders, diffusion models, and physics-informed generators are generative modeling approaches that can provide such variations. This can be done while encouraging the preservation of operational realism. Data expansion is translated into a relevant regime coverage that is governed. Meanwhile, the empirical training distribution is broadened along physically meaningful dimensions, while the generation of samples outside the realistic data manifold is constrained~\cite{qin2020diversity,paschali1901data}.

\subsection{Latent-space solution engineering}\label{solutionEngineering}
High-dimensional observations from physical assets can become flexibly actionable when they are mapped into structured latent design spaces that are typically of lower dimensionality. Latent spaces are drivers of solution engineering, which denotes, in this context, the construction, testing, and evaluation of candidate solution paths. Information relevant for the task is captured by the latent space through learned distribution parameters. These include the means and variances in the case of a \mbox{variational autoencoder (VAE)}. The regularization of the associated latent space is important. It can encourage continuity and structural organization in the latent space, depending on the objective, prior, and architectural choices. Another advantage of regularization is that it can improve generative modeling and facilitate the use of latent representations to downstream generative models~\cite{kouzelis2025eq}. Application-specific reconstruction and generation {tasks can also be supported by learned latent representations~\cite{chen2026beyond}. Observations, \textit{i.e.}, datasets given} as input with high dimensionality are encoded by a VAE into an approximate posterior distribution that is usually a Gaussian distribution over compressed latent variables parameterized using its mean {and variance. On the decoding side of the network, sampled latent space representations that result from the reparameterization trick are decoded into reconstructed data. Realistic output data can be generated}, even when not necessarily feasible. Here, realism should be understood in terms of similarity between the distributions of inputs and generated data. The range of operations supported to improve both adaptation and downstream decision support includes semantic mixing, transfer learning, scenario generation, sparsity compensation, and model refinement~\cite{nitzan2020face}. Solution engineering can be enabled by these operations when the resulting latent representations are used to construct and evaluate candidate solutions that are task-specific.

However, control-relevant variables, causal relationships, or
safety-critical information are not inherently preserved by latent-space representations. Nevertheless, when learned latent representations are combined with task-specific constraints and physical validation, the utility of emerging approaches for motion planning in robotics is demonstrated~\cite{ichter2019robot,noh2025latent}. Failures arising from unreliable out-of-distribution
predictions are further mitigated by uncertainty-aware latent safety filters~\cite{seo2025uncertainty}.
Accordingly, latent-space solution engineering is
treated as a mechanism for generating candidate
solutions. The task relevance, dynamic feasibility,
and safety of these solutions must be assessed
before execution.

The reuse of latent representations across tasks is facilitated by the preservation of task-relevant structures in these representations, thereby reducing the need to learn a new representation from scratch. A shared latent space maps different inputs into a common representation, allowing the preservation {of poses and motion similarity for human-to-robot motion retargeting~\cite{yan2023imitationnet}. A \text{transferred latent space} allows the adaptation and reuse of a learned latent representation across sensing modalities. This allows properties of objects to be inferred from indirect sensor data~\cite{saito2024latent}. Learned latent representations can} therefore be employed as reusable engineering assets for cross-modal transfer and task-specific inference. Adaptation, parameter selection, prediction, and control are potential applications.

Latent spaces also provide a basis for learning useful features from unlabeled data through the generation of learning signals from the data itself. In this domain of self-supervised representation learning, such as in SimCLR, augmented views of the same sample are brought closer through a contrastive loss~\cite{chen2020simple}. The pretext task is defined through augmentations such as cropping, color distortion, and Gaussian blurring~\cite{chen2020simple}. A core benefit is that a smart DT can use this approach to capture semantic similarity in data. Useful representations can be learned while a fully labeled dataset is not required. The anticipation of future states or events can be supported by these learned representations when combined with a predictive or temporal model. Anomaly screening, condition classification, and process monitoring can be facilitated by these representations through downstream models that have been appriopriately~selected.

\subsection{Goal coordination}
The decomposition and assignment of system-level objectives across distributed service modules of DTs are crucial for coordinated task execution. Distinct responsibilities of these services are clarified through the decomposition, which supports the integration of their contributions to shared objectives at system-level. Based on these responsibilities, task-specific input streams can result from the combination of multi-view data from digital shadows. Relevant modules can be selected by the DT from its service portfolio, and latent design spaces can be used to derive solution paths for downstream tasks, depending on the objectives (see Section~\ref{solutionEngineering}). Goal-oriented engineering decisions can then be made by cognitive and agentic mechanisms. These decision can be made using information represented in the latent space, which acts as an operational information space.

{Conceptually, this is aligned with a predictive world model, where the anticipation of action consequences and goal-directed planning are supported by a latent representation of the current environment or system state~\cite{lecun2022path,assran2025v}.	Several representations may be involved in the task coordination that is currently performed. While potentially preserving relevant information, mappings between the latent representations of different generative models can be exploited by a smart DT~\cite{asperti2023comparing}. Candidate outputs can then be related to subtasks along with confidence estimates. A monolithic model of the full physical surrogate is not required to support multi-objective operation. Objectives, selection of services}, and task allocation that is aware of the level of confidence are linked through a shared task context. Complex demands are therefore split into sequences of actions that can potentially be executed and assigned to automation, monitoring, optimization, or supervision.

\subsection{Confidence management}
Uncertainty estimates are required for the reliable qualification of predictions, recommendations, and interventions. The nature of the estimation target and its associated uncertainties must be considered. 

A decomposition of self-supervised representations into multiple Gaussian components provides an estimate of confidence~\cite{venkataramanan2023gaussian}. Latent parameter distributions across Bayesian network layers can also be modeled by VAEs to characterize predictive uncertainty~\cite{franchi2023encoding}. Another means of exposing uncertainty in neural models and training data is provided through density estimation in latent space~\cite{postels2020quantifying}.

Noise and inherent observational variability are reflected as aleatoric uncertainty. Missing model knowledge, insufficient training coverage, and reducible uncertainty that arises from incomplete state information can be framed as epistemic uncertainty~\cite{postels2020quantifying}. Latent-space quantile regression, combined {with calibrated uncertainty intervals for semantic factors, can be helpful in quantifying semantic uncertainty~\cite{sankaranarayanan2022semantic}. Risk-sensitive decisions in molecular prediction, product-quality assessment, and} clinical diagnosis, for instance, are supported by these estimates~\cite{nigam2021assigning,mowbray2022probabilistic,chardin2022learning}.

Confidence is influenced by the validity of the coupling between DTs and their physical counterparts. Whether the digital representation remains aligned with the current physical state { can be indicated by entanglement metrics such as timeliness and data completeness~\cite{fogli2024entanglement}. While the quality of the} physical-digital information exchange can be characterized, the uncertainty of model predictions cannot {be directly quantified by these metrics. The assessment of whether a recommendation is sufficiently} grounded, conservative operation is required, or supervision should be triggered is also informed by such metrics when combined with uncertainty estimates\colorbox{white}{\cite{bazaz20195,skobelev2022development,ruiz2021smart,minerva2023artificial,yu2024digital}}. Uncertainty can therefore be turned by confidence management into a mechanism to achieve operational qualification.

\subsection{Self-improvement}
Models and policies are required by operational learning to evolve after deployment. An essential part of the DT lifecycle is therefore training. Changing objectives, operating conditions, and performance feedback are addressed in response to learning strategies.

Online adaptation can be carried out for hyperparameters~\cite{bian2024machine}. These include network depth~\cite{mortlock2021graph}, discount rate, and learning rate~\cite{xie2024overlooked}. Within the same loop, interface-rate matching can be refined. Model accuracy in deep neural networks can be improved by such adaptations~\cite{lewkowycz2020training,yadav2023sparsity,azedou2023enhancing,bian2024machine,peluso2024deep,masum2021bayesian}. A complementary route for policy improvement is provided in reinforcement learning through the maximization of expected cumulative reward~\cite{eimer2023hyperparameters}.

{Common optimization strategies are Bayesian, grid, and random search~\cite{young2020distributed,muller2021local,kiran2022hyperparameter,cho2020basic,masum2021bayesian}. Despite the simplicity of grid and random search, they can be computationally demanding~\cite{masum2021bayesian,zahavy2020self}. When} evaluations are expensive, Bayesian optimization is recommended~\cite{masum2021bayesian}. Differentiable hyperparameters can be updated by metagradients directly through backpropagation~\cite{zahavy2020self}.

{A principled trigger for these updates is provided by uncertainty. More specifically, retraining}, adaptation, or supervised validation can be initiated by epistemic uncertainty when the DT encounters an insufficiently represented regime. Additional sensing, conservative policy selection, or escalation can be motivated by aleatoric uncertainty. 

Hence, the DT does not learn or update continuously by default. It actualizes itself only when there is enough evidence that an update is needed. This is, for example, the case when the system has entered a new operating regime. Another trigger is when uncertainty has become too high. When evidence and operating conditions justify it, only then is learning activated. For instance, epistemic uncertainty may indicate that the DT model does not know enough about the current regime, which induces retraining, the execution of an adaptation routine, or a supervision inquiry. On the other hand, if aleatoric uncertainty indicates that measurements are inherently noisy or the environment is too unstructured, then enhanced sensing in terms of quality and volume can be executed, a conservative motion behavior can be adopted, or an escalation can be started.

Self-improvement is distinguished from routine maintenance through this loop. When learning is required, which component should be updated and whether the update can be released safely, is determined by this loop.

\subsection{From smart-DT capabilities to caDT architecture}
The five capabilities form a closed progression from learning-ready evidence to lifecycle adaptation. Indeed, observations are transformed into transferable representations (Data and Cognitive Layers) and aligned with system objectives (Cognitive and Agentic Layers). They are then used to derive candidate solutions and executable paths (Agentic Layer) and qualified under uncertainty (Cognitive and Assurance Layers). Finally, they are refined through operational feedback (Cognitive and Assurance Layers), as depicted in Figure~\ref{fig:overvbiew}. The following section assigns these roles to six architectural layers and defines the role of each within the caDT.
\section{Six-layer architecture of the caDT}

\subsection{Infrastructure} \label{Infrastructure}

\begin{figure*}[t]
	\centerline{\includegraphics[width=2\columnwidth]{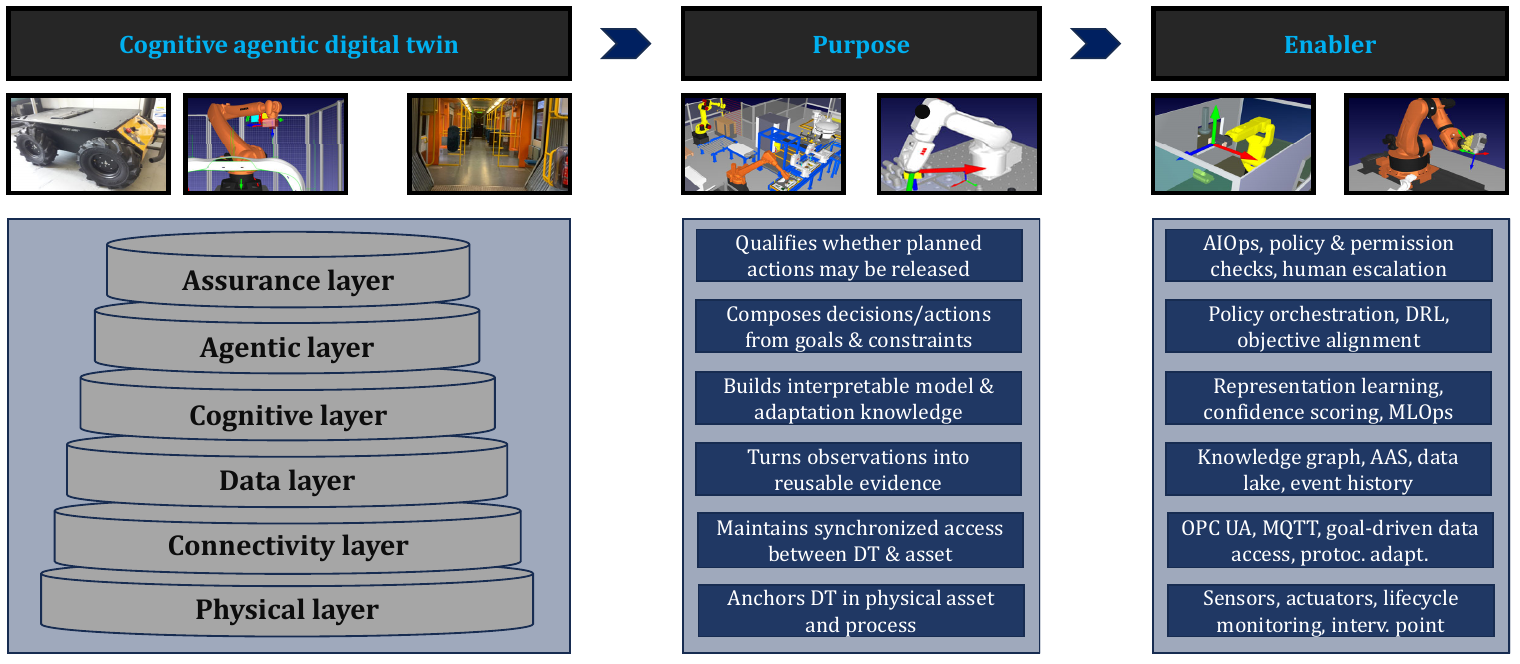}}
	\caption{Six architecture layers of the caDT (l.h.s.) as well as their purposes and \mbox{enablers~(r.h.s.).}}
	\label{fig:layer}
\end{figure*}

Merging several enabling technologies into a coherent stack is necessary, for instance, in the shift from Industry 4.0 through Industry 5.0 toward Industry 6.0. Capability layers that support one another form such an infrastructure, as depicted in Figure~\ref{fig:layer}. Each of them contributes functionalities that no single layer can deliver alone via interfaces mentioned in Table~\ref{tab:interface-standards}. This infrastructure, made up of six layers, thereby enables mechanisms through which collective intelligence can emerge among socio-technical ecosystems (see Tables~\ref{tab:cadt_gap_response}, \ref{tab:rag-cadt-six-layer}, \ref{tab:scenegraph_mllm_six_layers} and \ref{tab:marl_six_layer}).

\subsubsection{Physical layer}
{Industry 6.0 becomes executable at this layer. For this purpose, sensors and actuators expose states} of entities and execute actions associated with shared objectives pursued by the ecosystems. Actions are carried out within their operational limits. In this way, local controllers of components can identify deviations and {adapt their behavior as process conditions change~\cite{simonivc2024application}. Outcomes of local actions carried out at this} layer contribute to a shared evidence base for future interpretation and \mbox{collective~decision~making.}

For instance, sensing and actuation can be used beyond the local scope of a machine. These functions {can be exposed for discovery and interpretation by higher architectural layers or other actors. At the same time, these functions require a high degree of interoperability. Physical and digital actors,} such as other caDTs, can discover and invoke these functions across distributed machines and ecosystems. This capability is supported by concepts such as outcome-oriented sensing~\cite{jia2025goal,wu2026safety,zoofaghari2026semantic,gao2026integrated}, value-sensitive objectives~\cite{kaigom2020value}, asset administration shells~\cite{sakurada2025ten}, and semantic metadata~\cite{nagata2025semantipack}. 

Interfaces and standards involved in the underlying interoperable interconnection include OPC UA, MQTT, {Representational State Transfer Application Programming Interface (REST APIs)}, or fieldbus {protocols, such as PROFIBUS, EtherCAT, or Modbus (Table~\ref{tab:interface-standards}). Their selection depends on timing,} determinism, latency, and integration needs. Relationships between sensed states exposed by the Physical {Layer and shared objectives in higher architecture layers are structured using knowledge graphs and domain ontologies. Relevant examples include {Open Geospatial Consortium (OGC)} WaterML~2.0 {Hydrologic (HY)}}-Features~\cite{blodgett2018ogc,bai2025constructions}, {Sensor, Observation, Sample, and Actuator (SOSA)/Semantic Sensor Network (SSN)} ontologies~\cite{palma2025iliad}, and {Water Health Open Knowledge Graph (WHOW-KG)}~\cite{lippolis2025water}. The central advantage behind this representation is that physical changes that locally occur in isolated machines can be observed as effects at the ecosystem level.

\begin{table*}[t]
	\centering
	\caption{Representative standards for interfaces and technologies for the \mbox{architecture~of~caDTs.}
	{Meaning and description of terms that have been abbreviated in the second column in the middle of this table:} SysML = Systems Modeling Language; UML = Unified Modeling Language; BPMN = Business Process Model and Notation; AAS = Asset Administration Shell; WoT = Web of Things; TD = Thing Description; DDS = Data Distribution Service; ROS = Robot Operating System; XES = eXtensible Event Stream; RDF = Resource Description Framework; PROV-O = PROV Ontology; JSON-LD = JSON for Linked Data; SHACL = Shapes Constraint Language; SPARQL = SPARQL Protocol and RDF Query Language; XACML = eXtensible Access Control Markup Language; ODRL = Open Digital Rights Language; OAuth 2.0 = Open Authorization; OPA = Open Policy Agent; IDS = International Data Spaces; PLM = Product Lifecycle Management; OSLC = Open Services for Lifecycle Collaboration; STEP = Standard for the Exchange of Product model data.
	}
	\label{tab:interface-standards}
	
	\begin{tabular*}{\textwidth}{@{\extracolsep{\fill}}>{\raggedright\arraybackslash}l
			>{\raggedright\arraybackslash}p{0.30\linewidth}
			>{\raggedright\arraybackslash}p{0.34\linewidth}}
		\toprule
		\textbf{Interface category} & \textbf{Representative examples} & \textbf{Role in the caDT architecture} \\ \midrule
		Modeling interfaces
		&
		SysML, UML, Modelica, BPMN, AutomationML, OPC UA (information models). 
		&
		Specify structures of entities, intended behaviors, requirements, and relations between assets and tasks.
		\\
		
		Asset and description
		&
		AAS, W3C WoT TD.
		&
		Expose assets and services.
		\\
		
		Communication and execution
		&
		MQTT, DDS, ROS~2, REST, gRPC, OPC UA
		&
		Support data exchange and service invocation.
		\\
		Semantic and traceability of data 
		&
		XES, PROV-O, RDF, JSON-LD, SHACL, SPARQL
		&
		Represent events, provenance, semantic relations, constraints, queries, and evidence.
		\\
		Governance and assurance interfaces &
		XACML, ODRL, OAuth~2.0, OpenID Connect, OPA/Rego, IDS usage control &
		Encode permissions, access rights, delegation limits, escalation rules, and auditability. \\
		Integrating lifecycle engineering 
		&
		PLM, OSLC, STEP
		&
		Connect operational records to product data, requirements, procedures, and change objects.
		\\
		\bottomrule
	\end{tabular*}
\end{table*}

Adaptive actuation is a core capability of the physical layer that allows local actions of a system {to contribute to the materialization of adjusted objectives at the ecosystem {level.} In this regard,} simulation~\cite{kaigom2017physics,kaigom2014developing,kaigom2016toward,kaigom2020value}, optimization~\cite{kaigom2011optimal,kaigom2024potentials,hubel2023immersive,hubel2024codeless}, and generative control~\cite{kaigom2023natural,la2024toward} are useful in higher layers to explore viable alternatives and apply creative decisions~\cite{bremers2024can,maqbool2026towards}. Physics-based models can { bound and render physical behaviors that are reliable~\cite{quarteroni2025combining}. Whereas reinforcement learning relates} physical adaptation to measurable objective improvement~\cite{tang2025deep}, safe reinforcement learning~\cite{guan2025model} and constraint-based planning~\cite{vermaelen2025tumato,vashisth2026move,godet2025unifying} ensure the feasibility and execution of actions in terms of actuation capabilities at the Physical Layer. This aspect is also highlighted in Table~\ref{tab:marl_six_layer}.

In a farming scenario, for example, a caDT associated with agricultural activities may minimize irrigation under certain conditions. One of them is when another caDT related to the watershed broadcasts flood pressure. The Physical Layer of the local caDT can materialize the resulting decision related to responsible resource usage by reducing water use at the field level. This local action contributes to the reduction of flood-risk across the wider ecosystem.

\begin{table*}[t]
	\centering
	\caption{Open challenges and architecture-driven responses across the six caDT layers.}
	\label{tab:cadt_gap_response}
	\renewcommand{\arraystretch}{1.05}
	
	\begin{tabular*}{\textwidth}{@{\extracolsep{\fill}}>{\raggedright\arraybackslash}p{0.13\textwidth}
			>{\raggedright\arraybackslash}p{0.20\textwidth}
			>{\raggedright\arraybackslash}p{0.25\textwidth}
			>{\raggedright\arraybackslash}p{0.32\textwidth}}
		\toprule
		\textbf{Layer} &
		\textbf{Required transition} &
		\textbf{caDT-enabled capability} &
		\textbf{Challenge and response} \\
		\midrule
		
		\textbf{Physical} &
		Connected assets $\rightarrow$ outcome-driven sensing and actuation. &
		Goal-aware sensing, adaptive actuation, goal verification. &
		Disconnected local automation $\rightarrow$ sensing and actuation aligned with ecosystem goals and intervention feedback. \\
		
		\textbf{Connectivity} &
		Data transport $\rightarrow$ semantic coordination. &
		Semantic exchange, intent sharing, synchronization. &
		Data exchange without shared meaning $\rightarrow$ ontologies, semantic metadata, and intent representations. \\
		
		\textbf{Data} &
		Analytics-ready data $\rightarrow$ action-ready knowledge. &
		Knowledge integration, contextualization, living memory. &
		Fragmented data and relationships $\rightarrow$ contextualized knowledge and persistent operational memory. \\
		
		\textbf{Cognitive} &
		Local prediction $\rightarrow$ distributed ecosystem reasoning. &
		Uncertainty-aware context inference and impact prediction. &
		Cross-domain context ambiguity $\rightarrow$ contextual interpretation and prediction of action impacts. \\
		
		\textbf{Agentic} &
		Cross-domain decision support $\rightarrow$ goal-aligned, bounded intervention. &
		Policy-aware action selection, multi-agent coordination, feedback adaptation. &
		Unsafe or misaligned actions $\rightarrow$ multi-goal policies, authority limits, and human approval. \\
		
		\textbf{Assurance} &
		Local compliance $\rightarrow$ trustworthy collective intelligence. &
		Cross-domain access control, decision lineage, human oversight. &
		Limited cross-ecosystem trust and accountability $\rightarrow$ access control, traceable decisions, and oversight. \\
		
		\bottomrule
	\end{tabular*}
\end{table*}

The Physical Layer closes the sensing-to-actuation loop by executing actions and observing their {outcomes. Deviations are exposed as evidence for subsequent processing and knowledge extraction. Technologies deployed close to the physical system can support this process.} These include edge AI~\cite{gill2025edge,wang2025empowering,zhang2026toward,fu2026edge}, time-series databases~\cite{jing2026vmpq,zou2025design,jung2025sb}, and event-based processing~\cite{ghosh2025event,adra2025event,courtois2025spiking,silva2025recurrent}. Relations between action and outcome can be observed and made traceable by employing provenance mechanisms. These encompass frameworks such as unified lineage systems~\cite{jacques2025unified,rebbana2025metadata}. The synchronization of caDTs helps ensure that these relations remain verifiable across different layers. 

\begin{figure*}[t]
	\centerline{\includegraphics[width=0.8\columnwidth]{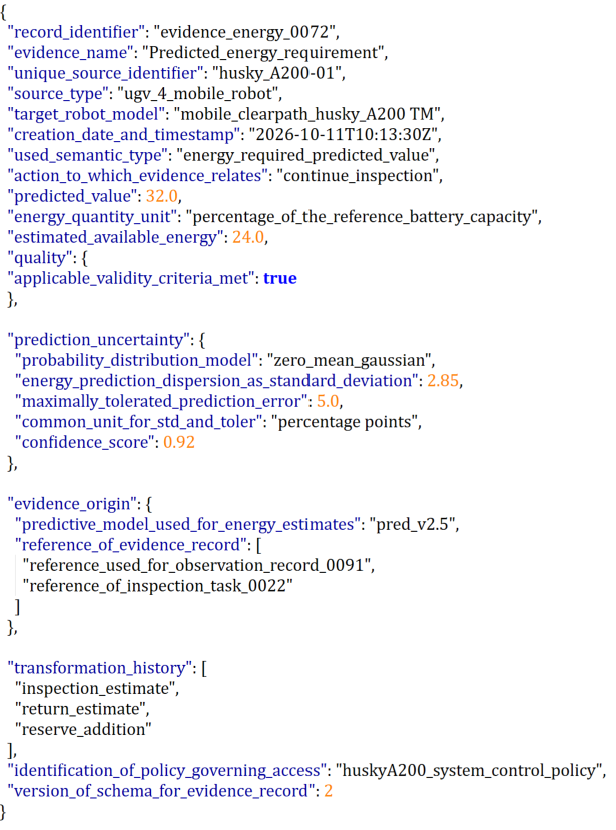}}
\caption{Example of evidence record associated with the prediction of the energy requirement {of the mobile robot. While trace records support the reconstruction of operational processes} by documenting events, decisions, and outcomes, evidence records enable the assessment and justification of decisions by characterizing observations, estimates, and predictions through their provenance, quality, and associated uncertainty.}
\label{record-picture-evidence}
\end{figure*}

Hence, the Physical Layer equips the caDT with an observation and actuation interface to the physical environment. While the connection between local actions and shared objectives is realized, resulting outcomes are evidence (see, for instance, Figure~\ref{record-picture-evidence}) for cognitive interpretation and {agentic~reconfiguration.} 

\subsubsection{Connectivity layer}
{For applications that pursue the Industry 6.0 framework, connectivity goes beyond data transport. It is a core operational characteristic when it comes to coupling across ecosystems in a goal-oriented way. Besides ultra-low latency, high capacity, and reliability, an essential requirement is to ensure} interpretability and task relevance, as well as the usability of data being exchanged. This helps consistently coordinate actions locally and their effects at the ecosystem level. Connectivity therefore enables the synchronization and exchange of contexts, the alignment of capabilities, and collective behavior among distributed actors~\cite{jia2025goal}.

Mediation is important at this layer. A reason is the support of task-grounded exchange of data at the ecosystem level. Another is the capability to link multimodal data to semantic structures. These encompass ontologies~\cite{sapel2025review}, asset administration shells~\cite{alexopoulos2025asset,kaya2025asset,pajpach2025asset,bacca2025empowering,lu2024mbd,de2024novel}, and knowledge-graph-based relations~\cite{shimizu2025accelerating}. They are particularly advantageous because data being exchanged is tied to heterogeneous entities. Actors, constraints, events, and expected outcomes are examples. Standardized exchanges of data between actors are also possible. For instance, access rights, role assignments, and constraint declarations are supported.

The roles of this layer can be illustrated using an example around industrial handover. Different meanings of a time delay can be drawn by three caDTs respectively associated with a mobile platform, a robot arm mounted on it, and a human operator. The delay can be accommodated to harmonize interaction and preserve task success. The robot arm may need an adjustment of its grip. The mobile base is likely to decelerate its motion or even pause its navigation. The human operator will probably interpret the {delay as a safety signal. When their caDTs share the task intent and safety context, they can align} motion timing and handover behavior. In this case, human safety and production remain connected. 
Objective change requires an effective realignment of action. The Connectivity Layer supports this goal through synchronization, orchestration, and traceability. Event-driven architectures~\cite{abbasi2025dynamic}, multi-agent coordination~\cite{sun2025multi,chen2026agentchain}, digital threads~\cite{wu2025digital,rodriguez2025toward,khanolkar2025decoding}, and negotiation protocols~\cite{okuhara2025constraint} are useful to align actions when actors pursue different objectives. Tensions are made identifiable through these mechanisms. This can be the case, for example, between production speed and safe \mbox{human-robot~interaction.}

{Being aware of and preserving conditions under which information can be trusted and reused is also enabled by this layer. Origin and transformation history can be recorded using provenance metadata~\mbox{\cite{lehmannmetadata,spoczynski2025atlas,hardjono2025decentralized}}}. Relevant contexts are directed to the appropriate caDTs by employing decentralized identifiers~\cite{almeida2025enabling,rong2022managing,huang2026agent}, which support actor and resource discoverability, together with semantic routing {mechanisms~\cite{wang2025reason,liu2026adaptive}. 
Beyond simple data forwarding, the Connectivity Layer in the proposed} architecture for caDT therefore elevates communication to semantic coordination for collective intelligence in Industry~6.0.

\subsubsection{Data layer}
Knowledge integration and living memory are core functions of the Data Layer in the architecture of a caDT. They are central and complementary functions to enable and sustain collective intelligence. Provided functionalities handle different time horizons and couple current understandings with earlier experiences. Therefore, caDTs can draw on accumulated operational knowledge to handle new situations across distributed ecosystems. 

Multimodal and multiscale datasets are connected with ontologies and knowledge graphs for integration purposes. Temporal and spatial data are linked with context models and digital threads~\mbox{\cite{zhao2022preliminary,reitenbach2020collaborative,ccolak2025using}}. This results in a more accurate and nuanced perception and understanding of involved phenomena using generative deep learning~\cite{elhambakhsh2025generative}.

Data collected from distributed ecosystems are turned into knowledge which is ready for both decision and action as well. Identity, decision capacity, and operational constraints are captured in actor models that are maintained alongside related assets, processes, and environment models. In general, knowledge is enriched with different levels of operational control that include rules, roles, and outcomes. The Data Layer therefore strengthens the Cognitive Layer (see Section~\ref{cognitiveLayer}) with context awareness that is structured and the Agentic Layer (see Section~\ref{agenticLayer}) with regulations derived from fused data across ecosystems for supervised interventions. Goal-oriented understanding and coordinated action are thereby driven by the integration of hybrid data and refinement of knowledge at the Data Layer.

Knowledge acquired, experiences made, and lessons learned across ecosystems are stored at the Data Layer. It acts as an enabler of living memory~\cite{stathis2002living,davlatov2026integration}. As an active knowledge base that is shaped by interaction, adaptation, and feedback, the living memory integrates and retains signals related to context, action, and outcomes. Past experiences are stored and made available for future interpretations and causal reasoning. The contextualization of ecosystems and inference of consequences can be carried out at the Cognitive Layer using the living memory. Conversely, decisions and rewards from the Agentic Layer are fed back into the knowledge base of ecosystems. Specifically, the Data Layer acts as a memory infrastructure across ecosystems for collective intelligence. 

In robotized servicing in space~\cite{kaigom2011optimal,priggemeyer2015virtual,jung2011fast,osterloh2024design}, the Data Layer of a spacecraft and the caDT of a servicing free-flying robot can integrate sensor data about the robot state and orbital context. Visual observations, {base attitude, actuator torques of the arm, and contact dynamics are linked with knowledge graphs and digital threads.} Servicing risks of grasping maneuvers to de-orbit the satellite can be assessed by the Cognitive Layer. Results are used by the agentic layer to constrain robotic manipulation during servicing~\cite{ermisch2026benchmarking}. Feedback from previous service attempts is stored. Therefore, the caDT can improve coordination across future missions without considering each operation as an isolated event. 

In the end-to-end case study about remote inspection from a moving train, the Data Layer of the caDT of the robot and the caDT of the expert integrate visual observations, robot states, as well as task instructions and inspection context. The detected battery, pose of the camera, position of the robot, and intent of the expert are then linked with task knowledge and prior records of the robotized inspection process. Datasets from remote, local sensors are thus turned into knowledge ready for decision. The visibility and reachability of the battery can be evaluated before robot motion is commanded. Feedback from earlier inspection or maintenance activities is stored by the Data Layer as living memory. Upcoming running cycles of the caDT can conduct the inspection without having to handle each new local observation as an event that is isolated.

\subsubsection{Cognitive layer}\label{cognitiveLayer}
Beyond predictions specific to a given task that is locally carried out, the Cognitive Layer delivers {context awareness and reasoning at the level of ecosystems. While the enabled intelligence is grounded in knowledge specific to the domain, learning across ecosystems is fostered by design. Transferable patterns are extracted across boundaries without centralizing data using federated learning and \mbox{semantic~interoperability.}}

The semantic basis for the Cognitive Layer is provided by ontologies and knowledge graphs. Meaning is thereby assigned to multimodal data. Contextual information can be shared across actors. Context retrieval and awareness, however, go beyond the application of general AI capabilities to a domain. {Rules, values, and constraints specific to ecosystems are embedded. As a result, outputs of generic AI are transformed into interpretations and recommendations which are aware of particularities of the considered domain. 
Possible futures are compared and risks are identified by caDTs by leveraging} predictive reasoning~\cite{chatterjee2026operational}. This function is supported by machine learning and simulation~\cite{kaigom2023metarobotics,rossmann2015erobotics,rossmann2013virtual}. Generating scenarios and interpreting diverse futures are realized using techniques, such as generative AI and foundation models. To sustain operational intelligence, behavior can be represented in the latent space of, e.g., a VAE. While latent deviations or large posterior dispersion can indicate situations that are abnormal or ambiguous, states close to learned latent regimes reflect familiar conditions. Decisions can be made with accuracy and confidence by harnessing e.g., learned latent manifolds~\cite{pitsiorlas2024latent}.
This role can be shown by revisiting the energy example. High energy demand can be predicted by the caDT from assuming colder weather and sensor evidence. A comparison of confidence estimates, risk levels, and demand forecast can be performed by caDTs associated with citizens and infrastructures. While the caDT related to a citizen can point out constraints related to affordability and care, the caDT tied to infrastructure is more likely to assign a higher priority to the stability of smart grids. Although these viewpoints are different, they are made visible by the Cognitive Layer. More importantly, roles, constraints, and values are taken into account in decisions related to energy management. 

{Before decisions are taken, the consequences of options are made understandable through impact prediction. In this regard, trade-offs are made explicit across ecosystems through Explainable \mbox{AI~\cite{gu2025demonstration,bergami2025extracting,chinnaraju2025explainable,wilkinson2026explaining}} and causal analysis.}
This can be illustrated within the scope of the energy example. The reduction of peak demand can be evaluated in comparison with grid stability and the well-being of citizens. Options are jointly assessed by heterogeneous caDTs and human actors. These alternatives are then aligned with goals at the level of ecosystem. These include sustainability, resilience, and quality of life.

Recall that an environment is composed in this work of distributed ecosystems. Neuro-symbolic and hybrid AI that combine neural models with symbolic structures, including ontologies, knowledge graphs, and constraint rules, form together the inference basis on which the Cognitive Layer builds at the environment level. Distributed learning and reasoning are supported through the exchange of model updates, semantic representations, and constraint information across caDTs. This happens while keeping raw data locally managed~\cite{othman2026heal,yang2025neuroagent,wei2025digital}. 
In the energy example, for instance, learning from demand patterns {and flexibility data can be achieved by caDTs associated with citizens and infrastructures. Whether the} peak demand should be reduced through household flexibility or shift of the industrial load is assessed by performing distributed reasoning. Interventions are not directly executed by the Cognitive Layer. Instead, options strengthened with awareness of knowledge and context are prepared by the Cognitive Layer for the Agentic Layer. Traceable reasoning is enabled in terms of making meanings, assumptions, confidence values, and evidence explicit across caDTs. 

\subsubsection{Agentic layer}\label{agenticLayer}
At the Agentic Layer, capacities of the caDT translate from reasoning support toward bounded actions that essentially strive to deliver desired outcomes. Knowledge aware of the current context is transformed {into interventions that are coordinated. These actions remain bounded by constraints related to the} specific domain being considered, the authority which has been delegated, and functions that are prevalent in~ecosystems.

Agentic capabilities of caDTs can be accomplished by using safe reinforcement learning, policy-based control, and multi-agent coordination~\cite{sun2025multi,huang2025multi,tang2025enhanced,pesce2023learning}. In this case, policies for behavior control purposes are shaped, dependencies related to other constituting entities in the ecosystem are coordinated, and strategies are adapted by performing simulated interactions and taking advantage of feedback from the physical world that is monitored~\cite{rossmann2015erobotics,rossmann2013virtual,kaigom2015supporting}.

An advantage of this approach is that it does not necessarily depend on large pre-collected datasets to train policies. Goal-oriented interaction with the target environment or a suitable simulation model provides the required experience for training. Continuous adaptation of the strategy is possible. This is done by adjusting reward functions during learning.

In the scenario that focuses on energy management, the peak-to-average ratio, total cost, and energy consumption can be reduced by caDTs of infrastructures and citizens by leveraging distributed deep {reinforcement learning for Intelligent Load Scheduling~\cite{chung2020distributed}. Balancing between the flexibility of} households, delayed production, and stability of grids is the objective of coordination between the caDTs. {Actions are recommended or realized within predefined rules and authorization boundaries. caDTs} employ autonomy based on reinforcement learning while considering full-state constraints, e.g., for safety reasons~\cite{zhang2023adaptive}. Loads that are not critical are automatically shifted by caDTs. However, approval by a human is required, especially before vulnerable households or critical production are affected. Therefore, the loop of actions is governed by the judgment and accountability of a human \mbox{who~supervises.}

Controlled and shared autonomy considerably benefits from explainable and monitored action. Action rationales and predicted effects should be presented by caDTs in a way that can be interpreted by humans. Observed effects and future policies can be revised more easily after their execution. In the example based on energy management, later interventions can be adjusted across relevant ecosystems. This is particularly important when reducing the stress of smart grids is likely to compromise the comfort of citizens.

Centralized control is not needed at the ecosystem level for the Agentic Layer to enable coordinated action. Actions are negotiated, constraints are exchanged, and decisions are coordinated by caDTs by means of distributed multi-agent protocols~\cite{krishnan2025advancing}. The formation of consensus is supported by a distributed authority~\cite{lee2024enacting,foote2026reactive,guo2026hierarchical}. Therefore, decisions can be shaped by multiple priorities. At the same time, the need for a single control point is avoided. In the energy scenario, the flexibility of consumption, balance of grids, and continuity of production are coordinated by caDTs of citizens and industrial {infrastructures. A key advantage is that their own constraints and priorities are preserved.
While the Cognitive Layer} provides functions for reasoning and proposing options to meet challenges after having clarified meanings, confidence levels, and impacts, resulting options are transformed at the Agentic Layer into bounded actions. In this work, the novelty of the Agentic Layer is that interventions are an integrated function that is distributed across ecosystems. This advantage distinguishes functions of the Agentic Layer from isolated automation.

\subsubsection{Assurance layer}
The Assurance Layer incorporates governance, privacy, and security within the caDT architecture. This layer ensures that caDT-based collaboration remains reliable, accountable, and secure. It specifies how {data can be accessed, utilized, and exchanged. Consequently, assurance is more than just technical} protection. It is a socio-technical requirement for trust, accountability, and legitimacy in caDT-enabled collectively intelligent ecosystems.

The Assurance Layer outlines decision rationales and conditions for escalation. The {involvement of participants is supervised by identity management, permissions that are based on roles, and delegation boundaries.} Consent and withdrawal mechanisms determine when involvement can be allowed or retracted. Thus, caDT operations are designed to remain governed within institutional and technical frameworks. Privacy and security enable individuals to maintain authority over their data, choices, and participation terms. In this case, the collaboration among sovereign entities and across interoperable ecosystems is facilitated. Protected data environments and privacy-preserving procedures enable controlled sharing without exposure of unprocessed, \textit{i.e.}, raw data~\cite{liu2025privacy,rahman2025federated,yuan2025approximate,truong2026enhancing,koutsoubis2025privacy,zhang2025privacy}. Zero-trust principles~\cite{gambo2026zero} and AI security~\cite{thayalan2025real} safeguard interactions from unauthorized access and adversarial interference~\cite{diao2026vulnerabilities,deng2025survey,khan2025unmasking}. Mechanisms based on blockchain can additionally enhance the Assurance Layer. Specifically, data provenance, decision authority, and action implementation can be secured against tampering and made auditable throughout distributed caDTs~\cite{ichikawa2017tamper,kumar2025enhancing,kumar2026trust,sun2020secure,yu2020enabling}.

{Governance also provides legitimacy to {caDTs.} It defines decision-making authority, action} permissions, and accountability mechanisms. Accountability is thereby architecturally supported through {explicit decision authority, traceability, and oversight. The Cognitive Layer is therefore useful for the} clarification of risks and requirements before decision making. 

In health logistics, for instance, the caDT of a delivery robot operating in a hospital can identify that a scheduled path intersects with a restricted care zone. Once the privacy threat is recognized, a more secure path can be recommended by the caDT through the expression of privacy as constraints followed by the adaptation of the constraint RRT* algorithm~\cite{li2026path} to the specific mobile robot and \mbox{application~challenges.} 

The Agentic Layer is also useful for the implementation of regulations and activation of human {approval when necessary. In a caDT, it could help the associated physical robot designed for care} assistance deliver medication to a room, for example. However, the caDT uses scheduling information to {identify the responsible nurse whose approval is required before the medication is administered. This} maintains the distinction between autonomous support and human responsibility.

In the end-to-end remote inspection use case, the Assurance Layer functions as a trust interface. The interaction between robotic intelligence, the traveling expert, and the industrial environment is regulated at this level to instill assurance and trust. Motion of robots, positioning of cameras, and actions related to the inspection task are coordinated by the Agentic Layer. The permission for interaction is specified by the Assurance Layer. Mechanisms for this purpose include delegation rules, safety limits, and procedures {for escalation. The goals that the robot may pursue autonomously are bounded. Circumstances under which a confirmation of the expert is required are regulated. Conditions under which action must be} aborted are specified.

Information about interruptions, overrides, and escalations is stored. Future governance activities learn from these traces. For instance, robots can repeatedly request access to a restricted area or attempt an action outside their delegated authority. In this case, the Assurance Layer can record patterns, flag the related behaviors, and update corresponding access or delegation rules.

Trace and evidence records
generated across the Assurance, Agentic, and Cognitive Layers of the caDT architecture are retained by the Data Layer. The reconstruction of reasoning, action selection,
and assurance decisions is supported by trace records,
while the assessment and
justification of decisions is enabled by evidence records. Confidence and uncertainty score can be used to this end. Both record types, \textit{i.e.}, trace and evidence, provide
complementary information for traceability and assurance.

{
\subsection{Architectural synthesis through interface-driven information and action flows}
\label{interface-mediated-flows}
Three aspects characterize the difference between an ecosystem enabled by a caDT and a DT with AI enhancement. First, the distributed nature and focus on specific actors are observed. Local perspectives are maintained and coordinated across boundaries of the ecosystem by multiple caDTs. Second, cognitive and agentic behaviors are observed. Beyond analysis and prediction, caDTs involved in such ecosystems aim at interpreting contexts, reasoning about options, and translating options they have selected into actions that are governed. Third, the ecosystem is aware of and makes use of assurance functions. Permission and accountability are embedded as core functionalities. At the same time, human supervision and traceability are built into the architecture by design.
	
It has not yet been clarified how information, constraints, permissions, and actions circulate across {the architecture of the caDT. This question is addressed by Figure~\ref{fig:architecture-flow}. One can see that the architecture is represented as two streams that are interconnected through interfaces. Physical operations can be} assessed as evidence for reasoning, coordination, and assurance in the upward path. Governed decisions are translated into delegations that are bounded, services which are invoked, and physical interventions in the downward path. Context, permission, and traceability are preserved by connected interfaces across the architecture to produce the agency of caDTs.	

\begin{figure*}[h]
		\centering
		\resizebox{0.9\textwidth}{!}{%
			{
				\begin{tikzpicture}[
					node distance=0.22cm,
					headbox/.style={
						draw=black,
						rounded corners=2pt,
						line width=0.45pt,
						fill=black!10,
						align=center,
						font=\scriptsize\bfseries,
						text=black,
						text width=4.65cm,
						inner sep=2.6pt
					},
					stagebox/.style={
						draw=black,
						rounded corners=2pt,
						line width=0.4pt,
						fill=black!3,
						align=center,
						font=\scriptsize,
						text=black,
						text width=4.65cm,
						inner sep=2.6pt
					},
					arrow/.style={
						-{Latex[length=1.7mm]},
						line width=0.45pt,
						draw=black
					},
					feedback/.style={
						-{Latex[length=1.7mm]},
						line width=0.4pt,
						draw=black,
						dashed
					}
					]
					
					\node[headbox] (LH) at (-4.35,0) {\textbf{Upward information flow}};
					\node[headbox] (RH) at (4.35,0) {\textbf{Downward governed-action flow}};
					
					\node[stagebox, below=0.30cm of LH] (u1)
					{\flowstage{Assurance Layer}
						{Assurable evidence, accountability, autonomy limits}
						{XACML, ODRL/IDS, OAuth~2.0, PROV-O, SHACL, audit log, OpenMetrics}};
					
					\node[stagebox, below=of u1] (u2)
					{\flowstage{Agentic Layer}
						{Coordination candidates, delegation options}
						{ROS~2 actions/services, MoveIt~2, Nav2, Kortex API, Clearpath API, task/orchestration API}};
					
					\node[stagebox, below=of u2] (u3)
					{\flowstage{Cognitive Layer}
						{Semantic interpretation, ambiguity, evidence grounding}
						{scene graph API, SPARQL, SHACL, RAG API}};
					
					\node[stagebox, below=of u3] (u4)
					{\flowstage{Data Layer}
						{Persistent task memory, provenance, event history}
						{AAS submodels, RDF/JSON-LD, XES, PROV-O, PLM, digital thread}};
					
					\node[stagebox, below=of u4] (u5)
					{\flowstage{Connectivity Layer}
						{Synchronized exchange, telemetry, service messaging}
						{5G NR, Wi-Fi, Ethernet, OPC UA, MQTT, DDS/ROS~2, REST/gRPC, RUTX50}};
					
					\node[stagebox, below=of u5] (u6)
					{\flowstage{Physical Layer}
						{Task-grounded observations, human input, action outcomes}
						{IO-Link, EtherCAT, CANopen, Modbus RTU/TCP, PLC I/O, robot I/O}};
					
					\draw[arrow] (u6.north) -- (u5.south);
					\draw[arrow] (u5.north) -- (u4.south);
					\draw[arrow] (u4.north) -- (u3.south);
					\draw[arrow] (u3.north) -- (u2.south);
					\draw[arrow] (u2.north) -- (u1.south);
					
					\node[stagebox, below=0.30cm of RH] (d1)
					{\flowstage{Assurance Layer}
						{Policy verdict, authorization, escalation, override}
						{XACML, ODRL, OAuth~2.0, IDS usage control, OPA/Rego, audit log}};
					
					\node[stagebox, below=of d1] (d2)
					{\flowstage{Agentic Layer}
						{Bounded delegation, task allocation, execution bounds}
						{ROS~2 actions/services, BehaviorTree.CPP, Nav2, MoveIt~2, ros2\_control, Kortex/Clearpath API}};
					
					\node[stagebox, below=of d2] (d3)
					{\flowstage{Cognitive Layer}
						{Grounded command, explanation, confidence context}
						{scene graph API, RDF/SPARQL, JSON-LD, RAG API, SHACL, JSON Schema}};
					
					\node[stagebox, below=of d3] (d4)
					{\flowstage{Data Layer}
						{Operational intelligence, provenance, task memory}
						{AAS submodels, RDF/JSON-LD, XES, PROV-O, OSLC, PLM, STEP/AP242}};
					
					\node[stagebox, below=of d4] (d5)
					{\flowstage{Connectivity Layer}
						{Command transport, synchronization, service invocation}
						{5G NR, Wi-Fi, Ethernet, OPC UA, MQTT, DDS/ROS~2, REST/gRPC, RUTX50}};
					
					\node[stagebox, below=of d5] (d6)
					{\flowstage{Physical Layer}
						{Execution, intervention, physical effect}
						{Kinova Gen3 I/O, Husky base interface, digital/analog I/O, EtherCAT, CANopen, Modbus RTU/TCP}};
					
					\draw[arrow] (d1.south) -- (d2.north);
					\draw[arrow] (d2.south) -- (d3.north);
					\draw[arrow] (d3.south) -- (d4.north);
					\draw[arrow] (d4.south) -- (d5.north);
					\draw[arrow] (d5.south) -- (d6.north);
					
					\coordinate (fbTopStart) at (u1.east);
					\coordinate (fbTopEnd) at (fbTopStart -| d1.west);
					
					\draw[feedback]
					(fbTopStart) --
					node[above,font=\tiny\itshape,text=black,align=center]
					{Evidence informs policy}
					(fbTopEnd);
					
					\coordinate (fbBottomStart) at (d6.south);
					\coordinate (fbBottomEnd) at (u6.south);
					\coordinate (fbBottomStartDrop) at ($(fbBottomStart)+(0,-0.30)$);
					\coordinate (fbBottomEndDrop) at ($(fbBottomEnd)+(0,-0.30)$);
					
					\draw[feedback]
					(fbBottomStart) --
					(fbBottomStartDrop) -|
					node[above,transform canvas={xshift=+4.15cm},font=\tiny\itshape,text=black,align=center]
					{Effects generate observations}
					(fbBottomEndDrop) --
					(fbBottomEnd);
				\end{tikzpicture}
}}
		
\caption{{The logic associated with the upward information and downward governed-action are linked  through} {interface-driven flows across the six-layer architecture. On the left-hand side, physical observations are transformed using upward interfaces into semantic, task, and governance records that become assurable {evidence.} On the right-hand side, assurance decisions are translated through interfaces into bounded delegation down to the final physical execution.} To close the loop, evidence to policy and physical effects to renewed observation flows are linked.}
\label{fig:architecture-flow}
	\end{figure*}
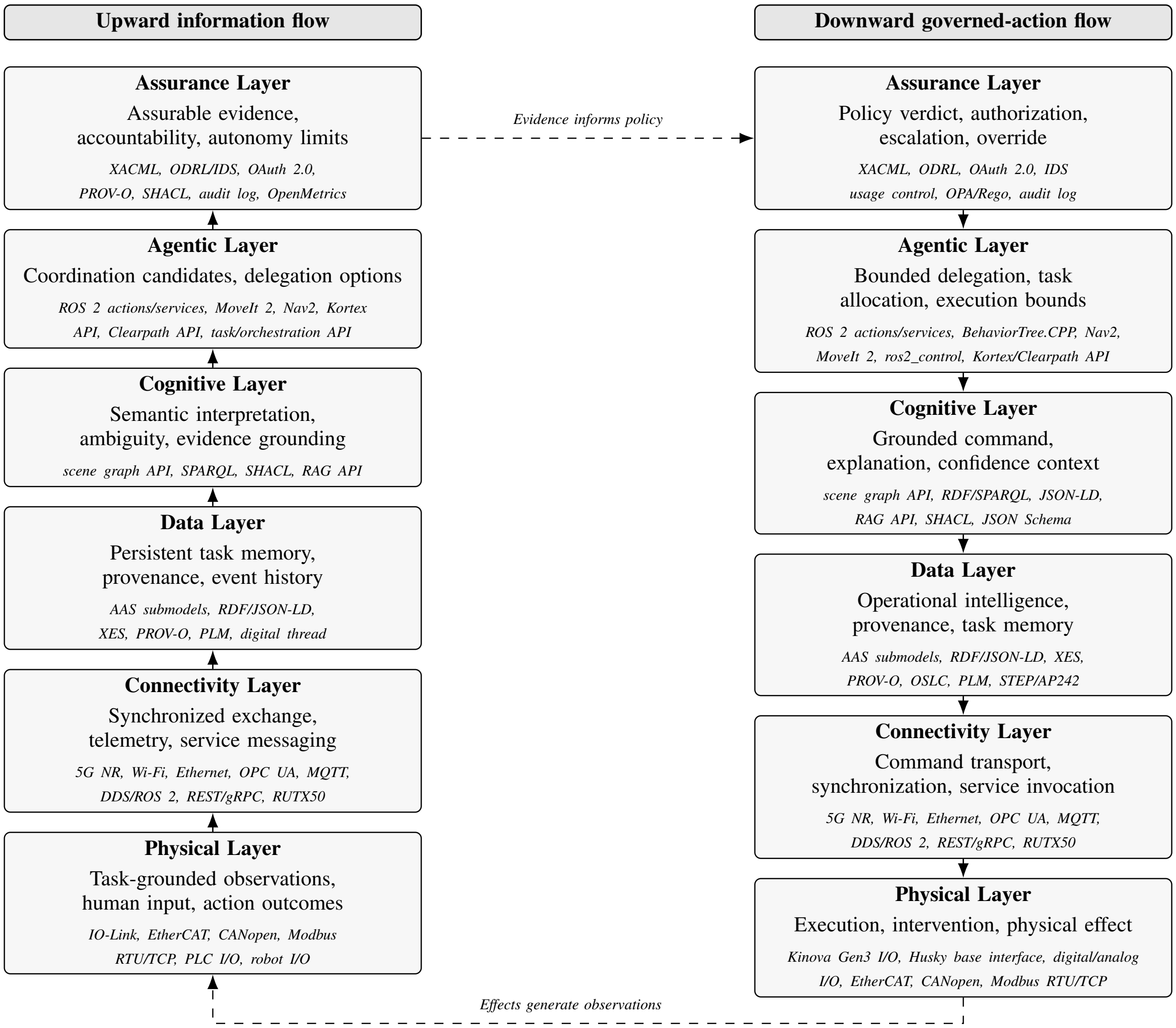
	
\subsubsection{Upward information flow}
{Sensor events, human inputs, and execution outcomes are exposed by the Physical Layer in the upward path. Interfaces and standards employed to this end include IO-Link, EtherCAT, CANopen}, RS-485/Modbus {Remote Terminal Unit (RTU)}, and {Programmable Logic Controller (PLC)} I/O. The boundary between physical operation and digital observation is defined by these interfaces. Local systems, such as robots and sensors, are made available to the services of the caDTs, the remote operator, and distributed digital components by the Connectivity Layer. Components, interfaces, and standards, such as Teltonika RUTX50, 5G NR, Wi-Fi, Gigabit Ethernet, OPC UA, MQTT, DDS/ROS~2, and REST/gRPC are leveraged to this end.
	
Task and provenance records are persisted by the Data Layer. This is done by taking advantage of AAS, RDF/JSON-LD, XES, and PROV-O. Scene graphs, memory, and evidence records are assessed at the Cognitive Layer. Scene-graph APIs, SPARQL endpoints, and RAG interfaces are used to this end (see Table~\ref{tab:rag-cadt-six-layer}). Structural completeness and semantic consistency are checked by constraints of SHACL. This is carried out before interpretation, assessment of ambiguity, and grounding of evidence are supported by~records, as also described in Table~\ref{tab:scenegraph_mllm_six_layers}.
	
\begin{table*}[t]
		\centering
		\caption{RAG pathway for activating the six-layer caDT architecture, primarily supporting the Data, Cognitive, and Assurance Layers.}
		\label{tab:rag-cadt-six-layer}
		
		\renewcommand{\arraystretch}{1.05}
		\setlength{\tabcolsep}{3pt}
		
		\begin{tabularx}{\textwidth}{
				>{\raggedright\arraybackslash}p{0.15\textwidth}
				>{\raggedright\arraybackslash}p{0.15\textwidth}
				>{\raggedright\arraybackslash}X
				>{\raggedright\arraybackslash}X
				>{\raggedright\arraybackslash}p{0.20\textwidth}
			}
			\toprule
			\textbf{RAG stage} &
			\textbf{caDT layers} &
			\textbf{RAG activation} &
			\textbf{Collective-intelligence value} &
			\textbf{Representative tools} \\
			\midrule
			
			(1) Data ingestion &
			Physical, Connectivity, Data &
			Collects cross-ecosystem operational records. &
			Consolidates fragmented inputs into retrievable evidence. &
			LlamaIndex, LangChain, Haystack, Docling. \\
			
			(2) Metadata contextualization &
			Data, Assurance &
			Associates task goals, permissions, and usage constraints. &
			Supports governed interpretation of evidence. &
			LlamaIndex, LangChain, Haystack. \\
			
			(3) Evidence memory &
			Data &
			Embeds and stores cross-domain evidence. &
			Supports task continuity and lifecycle learning. &
			Pinecone, Qdrant, Weaviate, Milvus, pgvector. \\
			
			(4) Query routing &
			Connectivity, Cognitive &
			Directs queries to relevant retrievers and knowledge bases. &
			Connects distributed evidence sources. &
			LlamaIndex RouterQueryEngine, LangChain routers, Haystack pipelines. \\
			
			(5) Retrieval &
			Data, Cognitive, Assurance &
			Retrieves evidence subject to access constraints. &
			Supports cross-domain evidence-based reasoning. &
			LangChain, LlamaIndex, Haystack retrievers. \\
			
			(6) Evidence fusion &
			Data, Cognitive &
			Combines cross-domain evidence and governance knowledge. &
			Supports trade-off assessment and goal alignment. &
			LangChain, Haystack, Cohere, Jina rerankers. \\
			
			(7) Grounded generation &
			Cognitive, Agentic &
			Generates explanations from retrieved evidence. &
			Grounds recommendations in traceable evidence. &
			OpenAI, Anthropic, Mistral, Llama, Gemini. \\
			
			(8) Evaluation loop &
			Data, Cognitive, Assurance &
			Checks evidence fidelity, relevance, permissions, and traceability. &
			Supports continuous evaluation and collective learning. &
			Ragas, TruLens, DeepEval, Phoenix, LangSmith. \\
			
			\bottomrule
		\end{tabularx}
\end{table*}
	
\begin{table*}[t]
		\centering
		\caption{{TM-SG-MLLM pathway for activating the six-layer caDT architecture.}}
		\label{tab:scenegraph_mllm_six_layers}
		
		\renewcommand{\arraystretch}{1.05}
		\setlength{\tabcolsep}{4pt}
		
		\begin{tabularx}{\textwidth}{
				>{\raggedright\arraybackslash}p{0.16\textwidth}
				>{\raggedright\arraybackslash}X
				>{\raggedright\arraybackslash}X
				>{\raggedright\arraybackslash}X
			}
			\toprule
			\textbf{Layer} &
			\textbf{Layer function} &
			\textbf{TM-SG-MLLM activation} &
			\textbf{Collective-intelligence value} \\
			\midrule
			
			(1) Physical &
			Perceives actors, states, and tasks. &
			Collects multimodal data on human intent, assets, and environmental conditions. &
			Establishes shared situational awareness. \\
			
			(2) Connectivity &
			Synchronizes task-relevant information. &
			Exchanges scene-graph updates, goals, and constraints. &
			Enables semantic coordination. \\
			
			(3) Data &
			Contextualizes states and outcomes. &
			Stores scene graphs, task states, and memory traces. &
			Establishes collective memory. \\
			
			(4) Cognitive &
			Interprets relations and uncertainty. &
			Combines MLLMs, graph reasoning, and retrieval. &
			Supports shared understanding and anticipation. \\
			
			(5) Agentic &
			Coordinates bounded actions. &
			Uses scene graphs for task selection and constrained intervention. &
			Supports accountable collective action. \\
			
			(6) Assurance &
			Enforces permissions and oversight. &
			Links evidence and decisions to policies and responsibilities. &
			Supports trustworthy collective intelligence. \\
			
			\bottomrule
		\end{tabularx}
\end{table*}
	
\begin{table*}[t]
		\centering
		\caption{{MARL pathway for activating the six-layer caDT architecture.}}
		\label{tab:marl_six_layer}
		
		\renewcommand{\arraystretch}{1.05}
		\setlength{\tabcolsep}{4pt}
		
		\begin{tabularx}{\textwidth}{
				>{\raggedright\arraybackslash}p{0.16\textwidth}
				>{\raggedright\arraybackslash}X
				>{\raggedright\arraybackslash}X
				>{\raggedright\arraybackslash}X
			}
			\toprule
			\textbf{Layer} &
			\textbf{Layer function} &
			\textbf{MARL activation} &
			\textbf{Collective-intelligence value} \\
			\midrule
			
			(1) Physical &
			Links actions to physical states and outcomes. &
			Agents observe states, execute actions, and receive feedback. &
			Connects collective decisions to operational effects. \\
			
			(2) Connectivity &
			Synchronizes agents and coordination signals. &
			Agents exchange observations, rewards, and constraints. &
			Supports distributed coordination. \\
			
			(3) Data &
			Stores interaction traces and feedback. &
			Records experiences, transitions, and rewards for learning. &
			Builds collective experiential knowledge. \\
			
			(4) Cognitive &
			Interprets states, goals, and uncertainty. &
			State representations and reward models support policy learning. &
			Supports adaptive reasoning under uncertainty. \\
			
			(5) Agentic &
			Selects and coordinates bounded actions. &
			MARL trains policies for planning and multi-agent coordination. &
			Enables coordinated action across caDTs. \\
			
			(6) Assurance &
			Enforces governance and action constraints. &
			Safety constraints, permissions, and policies qualify actions. &
			Supports accountable collective intelligence. \\
			
			\bottomrule
		\end{tabularx}
\end{table*}

Interpreted contexts of tasks and constraints of assurance are converted by the Agentic Layer into options of action spaces that are bounded. These alternatives are exposed by actions and services of ROS~2 as goal-oriented behaviors of robots with feedback, results, and semantics for cancellation. Planning manipulations for the Kinova Gen3 are supported by MoveIt~2. Goals during navigation and execution of a behavior tree for the Husky base are provided by Nav2. Capabilities and services of robots are connected to the delegation of the caDT using APIs. These include Kortex and Clearpath. Each bounded option is checked against permission, accountability, and constraints of autonomy functions of the Assurance Layer. Decisions of policies are recorded as assurable evidence. Mechanisms, such as XACML, ODRL/IDS policies, OAuth~2.0, PROV-O, SHACL, audit logs, and OpenMetrics, are employed to this end.	
	
\subsubsection{Downward governed-action flow}
The complementary transformation from governed decisions to physical effect is carried out by the {downward path. Whether an action is permitted, constrained, escalated, or overridden is evaluated by the Assurance Layer. Mechanisms for enforcement, such as XACML, ODRL/IDS policies, OAuth~2.0, OpenID Connect, OPA/Rego, and audit logs, are used to this end. Authorized decisions are transformed into bounded delegations by the Agentic Layer. Objectives of tasks, limits of autonomy, and constraints of execution are mapped to goal-oriented behaviors of robots. The dynamics are exposed for {coordinated~execution.} }
	
{Interfaces for execution, such as ROS~2 actions/services, BehaviorTree.CPP, Nav2, MoveIt~2,} ros2\_control, Kortex API, Clearpath API, task APIs, orchestration services, and MARL interfaces, are employed for this purpose.
Delegated actions are grounded in the current semantic context by the Cognitive Layer. Spark-DSG or scene-graph APIs, ROS~2 scene-graph topics/services, RDF/SPARQL endpoints, JSON-LD, RAG APIs, SHACL validation, JSON Schema, and explanation APIs are leveraged for this purpose. The meaning of tasks, confidence, ambiguity state, and supporting evidence are attached by these interfaces to the command. Lifecycle updates are recorded by the Data Layer. In this way, outcomes of decisions, constraints, and execution remain reusable across the digital thread. AAS submodels, PLM, STEP, and PROV-O are employed to structure and preserve the context. 
	
Commands and invocations of services are transported by the Connectivity Layer. Components and technologies, such as Teltonika RUTX50, 5G NR, Wi-Fi, Gigabit Ethernet, OPC UA, MQTT, DDS/ROS~2, and REST/gRPC, are employed to this end. Distributed robotic and digital components can take advantage of governed actions. The loop is closed by the Physical Layer. This is supported by Kinova Gen3 I/O or any other suitable API of a physical system, Husky base interfaces, digital/analog I/O, EtherCAT, CANopen, and Modbus RTU/TCP. Motions of robots or reactions of the physical system, interventions by humans, or another observable physical effect result from the command.}

\subsection{From layered architecture to design structures}
The six layers define distinct but connected functions. Physical, connectivity, and data layers anchor the caDT and prepare reusable evidence. Cognitive, Agentic, and Assurance Layers interpret this evidence, {compose responses, and qualify execution. Distinct decision responsibilities define the boundaries between the Cognitive, Agentic, and Assurance Layers. Task-relevant estimates, including predictive} uncertainty and confidence scores, are produced by the Cognitive Layer. Candidate actions  are generated, evaluated, and selected without granting execution authority by the Agentic Layer using these estimates. Selected actions are independently qualified by the Assurance Layer against evidence validity, confidence {thresholds, operational feasibility, and permissions before authorizing execution. Thus, confidence estimation} (Cognitive Layer) is separated from confidence qualification (Assurance Layer), and action selection {(Agentic Layer) from execution authorization (Assurance Layer). The next section translates these} responsibilities into reusable design structures for governed smart DTs.
\section{Architectural design structures for governed smart DTs}\label{smartDT}
Sensing, learning, adaptation, and intervention are required to realize actionable caDTs that can be organized into reusable structures. Four complementary patterns are defined in this section: context-aware, adaptive, self-supervised, and autonomous DTs. No maturity stages with increasing levels of sophistication are intended to be represented through these patterns. According to the objectives, evidence, and permitted degree of intervention of a concrete caDT, several structures can be combined by the caDT. While the capabilities and architecture stack represent the first and second layers of abstraction, the third level of the proposed framework emerges from these structures. 

In this sense, caDT layers are translated into reusable patterns for state interpretation, policy {adaptation, representation learning, and bounded action by these structures. Distributed DT services} are connected with AI/ML-enabled reasoning and assurance-bounded execution as an outcome of the resulting organization. 

Complementary foundations are provided by microkernel architectures and stand-alone microservices. The difference between both concepts depends on where functionalities they expose live and how tightly they are organized around a common core. Collaboration across edge, cloud, and device levels is supported by microkernel architectures and stand-alone microservices~\cite{wang2022mobility,hribernik2021autonomous,bellavista2023requirements,bellavista2024exploiting}.  

Shared resources, such as data and DT models, are the main infrastructures under the coordination of a microkernel. Specialized functions are added by loosely coupled or decoupled plugins while preserving isolation and extensibility~\cite{bellavista2023requirements,fogli2024entanglement}. Capabilities that evolve independently and change over time but rely on common DT resources, shared data, models, or state representations, are well suited to this pattern.

{Independently deployable DT functions are exposed by microservices. Here, independence denotes} the fact that each function can be deployed, updated, reused, scaled, or replaced across heterogeneous {environments without necessitating changes to other services. Priority classes, conditional resource allocation, and access policies are added by container orchestration to manage the scheduling, scaling, and control of microservices as they consume shared computing resources~\cite{bellavista2023requirements}}. Brokering, reconfiguration, and observability across heterogeneous DT services are further supported by ambassadors and adapters for interface mediation, service change accommodation, and exposition of service \mbox{interactions for monitoring \cite{kanai2024d2ecosys,bellavista2023requirements}}.

{Four structures are treated in the following subsections as architectural patterns. The software-oriented} discussion in~\cite{hribernik2021autonomous} is extended in terms of context awareness and adaptation. Learning under sparse labels comes from self-supervision. Bounded execution results from autonomy.

\subsection{Context-aware DT}\label{contextawareness}
\begin{figure*}[h]
	\centerline{\includegraphics[width=2\columnwidth]{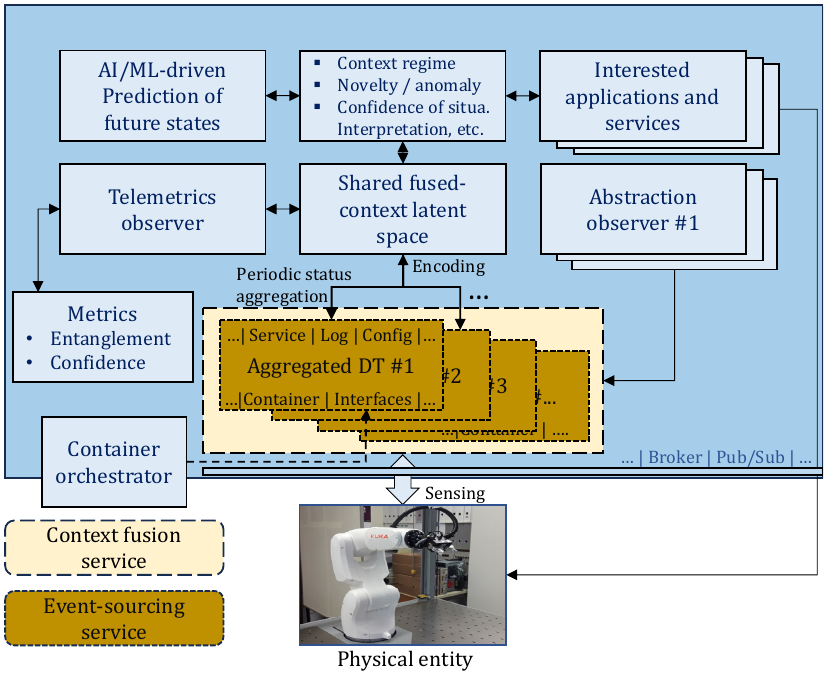}}
	\caption{{An architecture} for the context-aware DT, which is adopted from~\cite{bellavista2023requirements}, as well as adapted and extended with different microservices, a shared fused-context latent space, and corresponding context awareness.}
	\label{fig:archiContext}
\end{figure*}

Distributed observations are turned into a decision-ready operational state by context awareness. Before adaptation or action is considered, what is happening in the coupled asset, process, or socio-technical system must be determined by the DT, as depicted in Figure~\ref{fig:archiContext}. Conditions relevant to troubleshooting, recovery, and protection are revealed by functional, situational, and operational states. This function is extended by AI/ML beyond rule-based recognition. Part of the internal state representation can then become risk severity.

The required internal structure is provided as mental models~\cite{rossmann2014mental,rossmann2013virtual,kaigom2013new,guiffo2013simulation,atorf2013new}. Relevant entities, {relations, and constraints are represented by these models~\cite{bellavista2023requirements}. Spatial, temporal, and environmental information from sensors or other DTs are parts of the evidence. Several views need to be fused to} interpret evidence, as shown in Figure~\ref{fig:archiContext}. Correlated characteristics across these views can be identified through cross attention~\cite{marcoccia2024improving}. Fused governing features are mapped into a shared latent space using deep neural networks~\cite{wu2018multiple}. Regime recognition, novelty detection, abnormality assessment, and confidence estimation are supported by the resulting representation.

Observer, adapter, ambassador, event-sourcing, and fusion patterns are useful for the implementation {of the multi-source setting in Figure~\ref{fig:archiContext}. Asset state, environment, and service health are monitored by} observer services. Heterogeneous source formats are converted by adapters into DT-compatible messages. Communication with sensors, APIs, and legacy services is mediated by ambassadors. A streaming layer such as Kafka allows to publish relevant changes that are retained as traceable events. Streams are aligned, temporal and semantic inconsistencies are resolved, and a coherent operational model is produced by the fusion service.

The interpretive entry point of the caDT is therefore produced by context awareness. Current state, relevant conditions, and feasible intervention boundaries are identified to this end. Controlled adaptation is enabled by this operational view.

\subsection{Adaptive DT}\label{adaptivedigitaltwin}
The validity of DTs is preserved by adaptation under changing conditions. Models, policies, or service configurations may need to change while synchronization with the coupled entity is maintained once the current situation is clarified. Uncertain states are accommodated through adaptations in learning-enabled control~\cite{dawson2023safe}.

An inner loop for model fidelity can be combined with an outer loop for policy optimization and operational planning by a cascaded structure~\cite{dai2022adaptive}. The digital representation is aligned with the coupled system by the inner loop. How adaptation should proceed is determined by the outer loop. This decision can be supported by reinforcement learning by identifying actions through which long-term performance is improved. Short trajectories can also be simulated by a dynamics model, allowing action values to be estimated more accurately by Q-learning~\cite{feinberg2018model}.

\begin{figure*}[h]
	\centerline{\includegraphics[width=2\columnwidth]{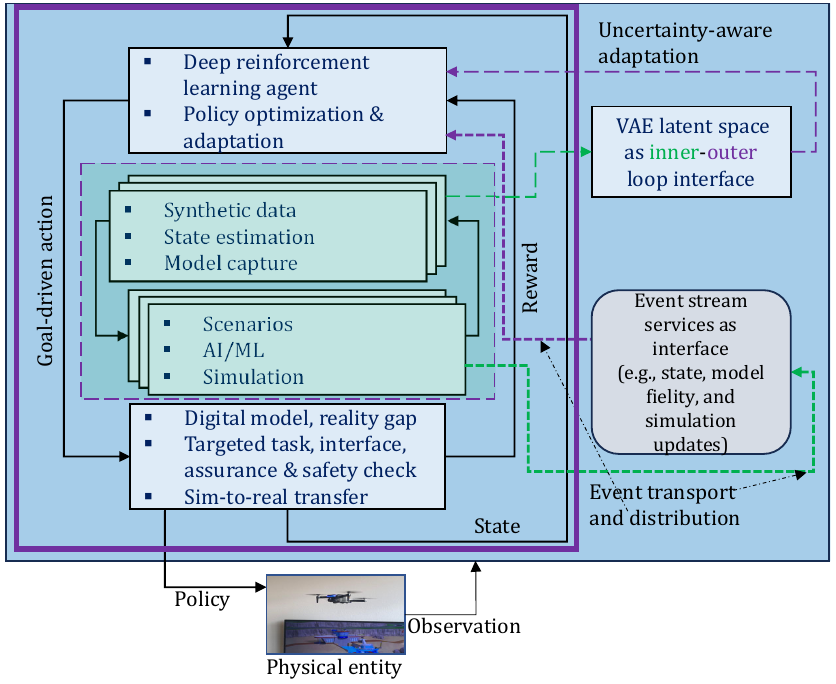}}
	\caption{An architecture for the adaptive DT, which is adopted from~\cite{dai2022adaptive}, as well as adapted, extended, and enriched with VAE-latent space uncertainty handling and event-stream microservice layer as an interface between the inner fidelity- and outer RL-loop.}
	\label{archiu:adaptive}
\end{figure*}

This logic is extended by goal-conditioned learning. Reusable skills can be acquired by a smart DT from self-imagined goals~\cite{nair2018visual}. A latent representation learned by a VAE that encodes data from a digital shadow can be sampled as a goal and used to train goal-conditioned policies, as shown in Figure~\ref{archiu:adaptive}~\cite{nair2018visual}.

Behaviors in previously unseen situations can be supported by the resulting policy when new data appear~\cite{nair2018visual}. Model fidelity is therefore linked by the latent space with policy adaptation. The inner-loop evidence allows for learning the latent space that is employed by the outer loop for goal generation, optimization, and uncertainty-aware adaptation.

Lifecycle consistency remains necessary. The validity of the DT is lost when the physical surrogate changes but its digital representation, semantic model, or learned policy remains outdated. {Reliable updates are constrained by factors that include data quality, fault tolerance, and communication latency~\cite{dai2022adaptive}. Semantic continuity is made especially important by structural upgrades and other} lifecycle~changes.

Sensor data, states of entities, lifecycle events, and operational constraints are linked to explicit concepts using ontologies. Physical changes can be kept semantically aligned with digital updates. Hence, consistency between an evolving physical entity and its digital representation is preserved by this coupling. Traceable and temporal information exchange is supported by ontologies~\cite{erkoyuncu2020design}. Reasoning over existing facts is added by knowledge graphs, and agility during reconfiguration is improved~\cite{erkoyuncu2020design}. Missing classes can be added through ontology learning and engineering supported by deep learning and large language models~\cite{bhattacharya2024developing,mateiu2023ontology}.

{A suitable implementation is provided by a policy-orchestrated, event-driven microservice architecture. The structure in Figure~\ref{archiu:adaptive} can be decomposed into services for state alignment, policy optimization, and execution. State estimates, simulation parameters, and model-error indicators are updated by the inner loop. Adaptation options are evaluated by the outer loop through an RL policy service and supporting planning services.}

Selected outputs are converted by policy orchestration into model updates, resource reconfiguration, or execution-plan changes. State changes, degradation signals, and operational conflicts are distributed {by the event-driven choreography using MQTT or {Neural Autonomic Transport System (NATS)}. As models,} simulators, or execution services change, interface compatibility is preserved by adapter services. Unreliable services are isolated by circuit breakers before adaptation decisions or synchronization between {physical assets and their DTs are distorted. Deployment, scaling, and runtime management are then} supported by Kubernetes after the policy output has been translated into actions that can be executed.

The outer-loop result can be exported as a package. It contains the learned model and logic of the {caDT necessary to use the model. Specifically, the learned policy, state representation, action space}, objective definition, confidence estimates, and deployment metadata are contained in this package. After validation, it can be deployed as a service of the caDT (see Section~\ref{caDT}). Adaptations may be recommended or triggered by the service. Policy checks and supervision rules are applied by the assurance engine.

{Sim-to-real adaptation is connected with the physical entity through a validation gate. Action candidates} are selected and proposed by the RL policy service to the validation gate for evaluation purposes. The feasibility of actions under model uncertainty is tested using simulation services. Action commands and hardware executions occur only when safety limits, confidence thresholds, operating constraints, and interface sample-rate requirements are satisfied. The fidelity of the inner loop and policy refinement in the outer loop are then supported by feedback from physical assets.

Operational evidence is transformed into controlled updates of models, policies, and services by the adaptive DT. Lifecycle consistency is preserved using traces from accumulated evidence. The operational basis for reusable learning of representations and refinement of policies is enabled by data streams. These include feedback from governed adaptation and retained evidence.

\subsection{Self-supervised DT}\label{selfsupervised}
Unlabeled or weakly labeled observations are converted into reusable abstractions through self-supervision. Relevant situations are identified by context-aware DTs, while validity is preserved under change in the case of adaptive DTs. Representations of world dynamics are added by self-supervised DTs without {depending on exhaustive annotation~\cite{lecun2022path}. When labels are sparse, costly, or incomplete, self-supervision} becomes essential.

Learning signals are created during pretext tasks from the data itself. A prominent example is given by contrastive learning. In representation space, related views are moved closer, while a separation of {unrelated views is achieved. Semantic features without manual labels can be produced by restoring} disordered context in image processing~\cite{chen2019self}. These features are transferred and fine-tuned with limited labeled data~\cite{chen2019self}. Annotation dependency is reduced. Furthermore, task-specific {adaptation~is~preserved.}

Parameter-efficient, domain-adaptive, or modular techniques can be used during fine-tuning. As such, they help adapt pretrained models to tasks that are specific to the caDT. This is done while limiting the need for full retraining, as summarized in Table~\ref{tab:fine_tuning_comparison}.

{Pretrained models are adapted in LoRA/QLoRA~\cite{he2026pitvqa,liu2026edgenav,shen2025accurate} through low-rank updates. They are} aligned with DT, robotics, or industrial {data through domain-/task-adaptive tuning. Small trainable modules are inserted during adapter tuning into a shared base model.} Learned representations are transferred by these techniques into caDT functions without full retraining.

\begin{table*}[h]
	\centering
	\caption{Design-oriented selection of fine-tuning techniques for caDT services.}
	\label{tab:fine_tuning_comparison}
	\tablefontsize
	\begin{tabular*}{\textwidth}{@{\extracolsep{\fill}}>{\raggedright\arraybackslash}p{0.19\linewidth}
			>{\raggedright\arraybackslash}p{0.17\linewidth}
			>{\raggedright\arraybackslash}p{0.18\linewidth}
			>{\raggedright\arraybackslash}p{0.18\linewidth}
			>{\raggedright\arraybackslash}p{0.14\linewidth}}
		\toprule
		\textbf{Technique} 
		& \textbf{Basic idea} 
		& \textbf{caDT use} 
		& \textbf{Architectural value} 
		& \textbf{Limitation} \\
		\midrule
		LoRA/QLoRA~\mbox{\cite{he2026pitvqa,liu2026edgenav,shen2025accurate}}
		& Adapt a frozen pretrained model through small low-rank update matrices. 
		& Parameter- and compute-efficient specialization of large pretrained models for engine-specific tasks. 
		& Low-cost adaptation with exchangeable task modules. 
		& Domain alignment remains data-dependent. \\
		Domain-/task-adaptive tuning~\cite{yang2024tavp,granados2026evolving,zhang2025tapweight,alyami2025domain}
		& Continue training the pretrained model on domain- or task-specific data. 
		& Alignment with limited DT-, robotics-, or industrial data distributions. 
		& Improves domain relevance before downstream deployment. 
		& Lower modular reuse across services. \\
		Adapter tuning~\cite{chen2025dat,qu2025adaptgcd,zhang2025brain,yan2025generalizing,zhao2026representation}
		& Insert small trainable modules into a mostly frozen pretrained model. 
		& Modular reuse across grounding, cognitive, agentic, and assurance services. 
		& Shared base model with service-specific intelligence modules. 
		& Performance limited by adapter capacity. \\
		\bottomrule
	\end{tabular*}
\end{table*}

{A deployable model package represents the result. Tuned weights, adapters, task-specific heads,} configuration files, preprocessing settings, metadata, and version information may be included in the package. After validation, the package is deployed as a task-specific caDT microservice. Although this service is primarily part of one caDT engine (see Section~\ref{caDT}), it nevertheless remains accessible through APIs or event streams. A fully tuned model, a frozen base model with adapters, or LoRA/QLoRA modules can be exposed through the service. The resulting capability can be reused by grounding, cognitive, and agentic services. The operations of the services are constrained by assurance services introduced in Section~\ref{caDT}.

\begin{figure*}[h]
	\centerline{\includegraphics[width=2\columnwidth]{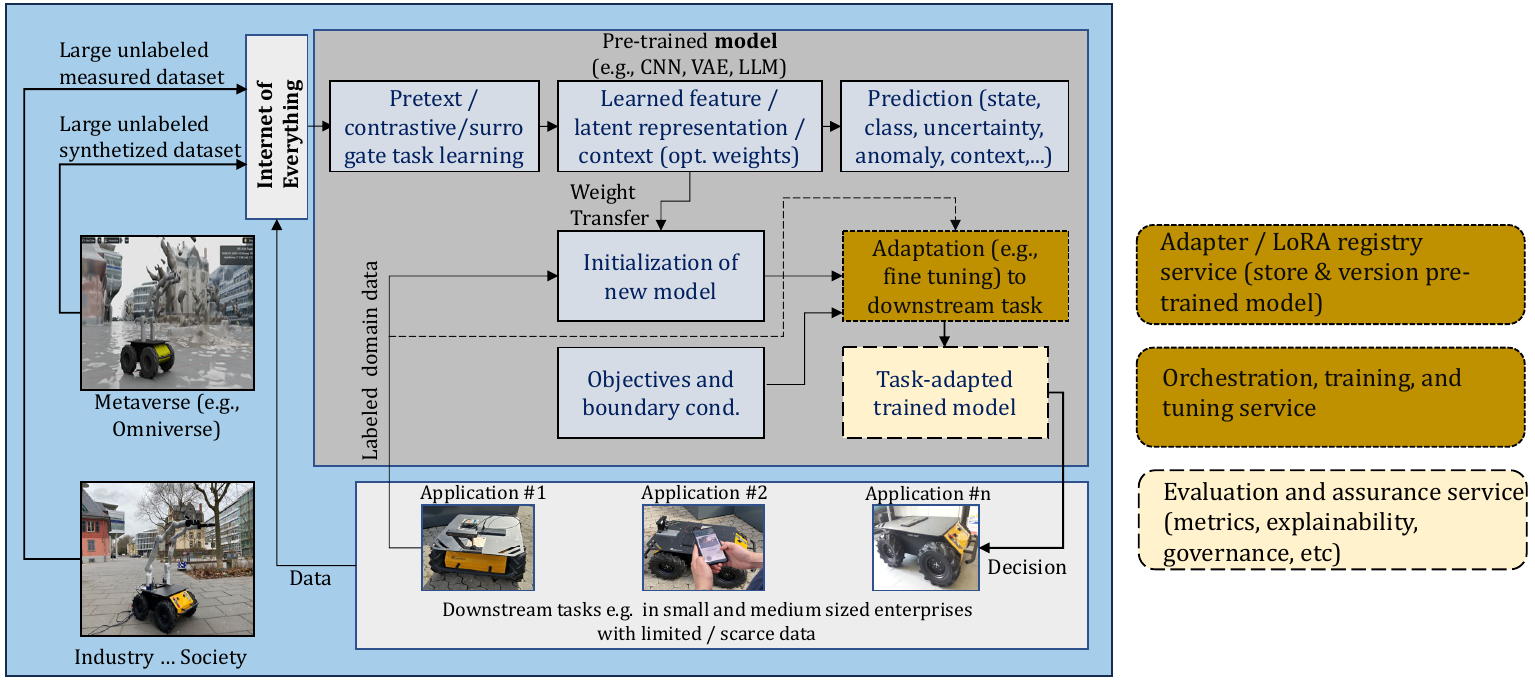}}
	\caption{An AI/ML-driven structure of the self-supervised DT.}
	\label{fig:self}
\end{figure*}

{The learning basis can be broadened in Internet of Everything-(IoE)-enabled environments.} Continuous and heterogeneous observations are provided by connected assets, sensors, users, and digital services. The usefulness of this approach is considerable when operating contexts change rapidly and exhaustive labeling is infeasible. While the learning mechanism is provided by generative, contrastive, or hybrid methods, as highlighted in Figure~\ref{fig:self}, the IoE acts as a data environment.

{Self-supervision is made traceable and deployable by deploying four microservice patterns. Observations} are standardized using adapters. Training and validation are coordinated through pipeline~orchestration. Versioned packages are preserved by means of model registries. Learned representations are exposed {by feature stores. Duplicated learning pipelines are avoided and consistent reuse is supported across} cognitive, adaptive, and autonomous services by these patterns outlined in Section~\ref{caDT}.

{The learning bridge to bounded autonomy is therefore provided by self-supervision. Reusable} representations for interpretation, adaptation, novelty detection, and uncertainty estimation are created by self-supervision. Familiar conditions are distinguished by autonomous DTs from weakly supported states before action is selected. 

\subsection{Autonomous DT}\label{autonomousDT}
\begin{figure*}[h]
	\centerline{\includegraphics[width=2\columnwidth]{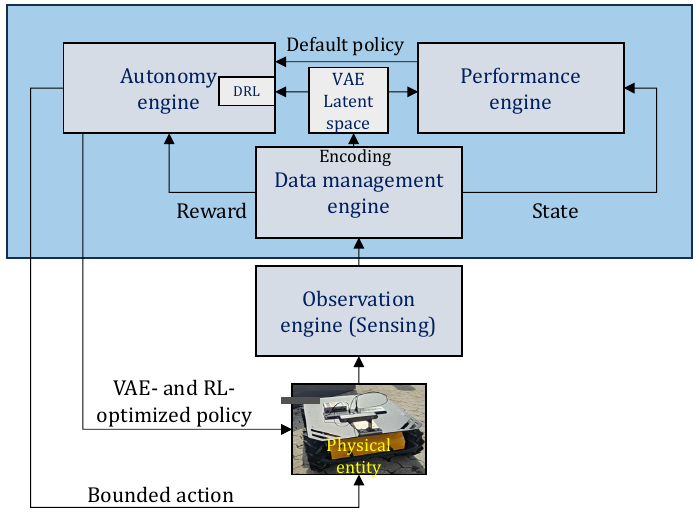}}
	\caption{{Architecture of the autonomous DT} adapted from~\cite{khan2020requirements}.}
	\label{fig:autonomous}
\end{figure*}

The smart DT can be extended from monitoring and adaptation to goal-directed intervention. Bounded autonomy is employed to this end. For this purpose, an evaluation of operating conditions, a derivation of response options, and a release of actions only when objectives and operating limits permit them are necessary. Data management, performance assessment, and autonomy-based decision-making form the three organizational and structural pillars, as depicted in Figure~\ref{fig:autonomous}.

{In fact, synchronized observations, contextual evidence, and lifecycle memory are maintained through} the data management engine, as described in Section~\ref{contextawareness}. Objectives, constraints, and degradation limits are checked by the performance assessment engine. Mechanisms similar to Section~\ref{adaptivedigitaltwin} may be triggered by resilience targets. Bounded actions under uncertainty assessed as in Section~\ref{selfsupervised} are selected by the autonomy and decision engine. Adaptation, recovery, and reconfiguration are possible actions. Escalation is triggered in the case of low confidence.

Complementary mechanisms are provided by generative learning and reinforcement learning. Operating regimes can be encoded and uncertainty is exposed through deviations from learned distributions by VAE-based models. Familiar states can thereby be distinguished from novel or weakly supported {conditions. Obtained representations are then used by reinforcement learning to derive policies for} adaptation, recovery, reconfiguration, or control.

Policy learning is improved under dynamic conditions by attention and recurrent memory~\cite{khan2020requirements}. Relevant components, constraints, or services are core aspects on which attention focuses the policy. Earlier states, actions, and delayed effects are retained by temporal memory. Under partial observability, progressive degradation, and long-horizon objectives, both are useful because they strengthen the policy in the identification of what matters now while preserving information helpful to interpret how the current state has evolved.

{Resilience is also supported by autonomous DTs through model adjustment, graph-based} dependency representation, and generative design exploration~\cite{hwang2026autonomous,khan2022challenges,galuzin2022autonomous,wu2023generative}. The adaptation of simulation parameters contributes to the preservation of stability under shock propagation~\cite{erleben2004stable}. Relations among components, environments, and processes are encoded in graph-based representations for autonomous {reconfiguration~\cite{galuzin2022autonomous}. While candidate designs are generated by graph VAEs, feasibility and prior knowledge are preserved by human constraints~\cite{wu2023generative,hwang2026autonomous}. Explicit engineering constraints therefore} bound~autonomy.

{A structure that separates decision flow, command gating, and resilience control is required for execution. State evaluation, simulation validation, execution, and feedback are coordinated by a saga or process manager. Confidence, risk, and permissions are evaluated at a command gate before the physical surrogate is addressed. Whether execution remains allowable is determined depending on \mbox{operating~constraints.}}

{The action path is protected through the deployment of circuit breakers and bulkheads. They are} deployed to isolate failures and contain their effects. Specifically, calls to unreliable or slow components are stopped by circuit breakers before stale validation results produce invalid commands. Safety-critical functions, including collision checking and hardware access, are isolated from logging, visualization, and analytics using bulkheads. Without compromising critical execution, local failures can therefore \mbox{be~contained.}

The autonomous DT is the structure that is closest to agency. Evaluation, planning, validation, and bounded execution are combined through this structure. This autonomy is governed by the caDT through cognitive interpretation, lifecycle grounding, decision composition, and assurance-bounded release.

\subsection{From smart DTs to governed caDTs}
A caDT can integrate the four complementary structures, which may coexist. Operational interpretation is realized by context-aware functions. Validity of the caDT-based representation of the physical sibling is preserved by adaptive functions even under change. Reusable representations arise from self-supervised functions. Coordinated interventions with defined limits result from combining multiple constraints within autonomous functions. An implementation architecture that coordinates models, services, decisions, and release constraints is required for their integration.
\section{Microservice-based caDT} \label{caDT}
\begin{figure*}[t]
	\centerline{\includegraphics[width=2\columnwidth]{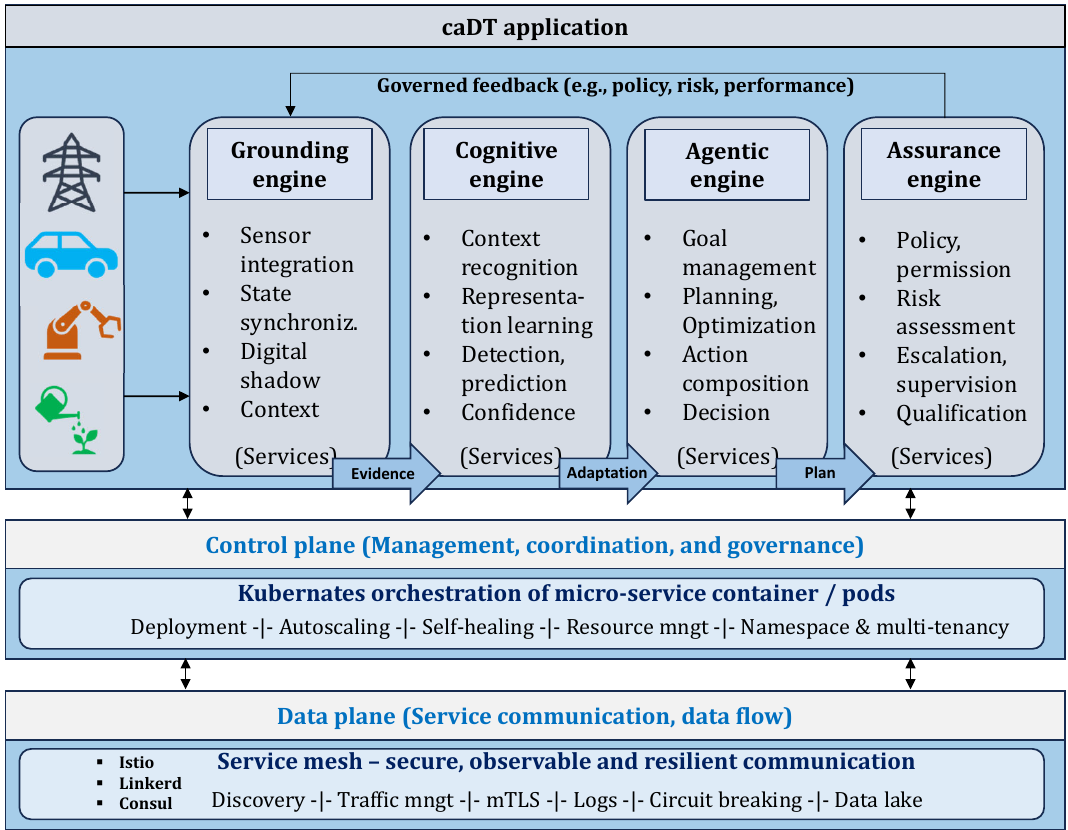}}
	\captionsetup{margin={0cm,0cm}}
	\caption{{Governed caDT through interaction of intelligence, orchestration, and \mbox{runtime~communication.}}}
	\label{fig:caDT}
\end{figure*}

An implementation architecture that brings interpretation, adaptation, learning, and bounded intervention into one coherent runtime structure is required for the transition from design structures for smart DTs to an operational caDT. Notably, these four high-level functions (overall caDT functionality) are not concentrated in a system with a monolithic structure. {Instead, they are distributed across loosely coupled services (operational functionality provision) by the proposed architecture. Explicit} interfaces, defined data contracts, and clear roles characterize the services. Each of these services that implements the patterns listed in Table~\ref{tab:dt_design_patterns} can be deployed, updated, scaled, and governed independently, as depicted in\colorbox{white}{Figure~\ref{fig:caDT}.} The mapping of AI/ML-based smart-DT capabilities, through which the four high-level functions are largely enabled, to caDT architectural layers is condensed in Table \ref{tab:capability_layer_mapping}. The realization of reusable DT structures  (logical functionality organization) based on microservice-driven caDT engines (computational functionality realization) is summarized in Table \ref{tab:structure_engine_mapping}. The mappings are not one-to-one. 

\begin{table*}[t]
	\centering
	\caption{Microservice design patterns for governed smart DT structures. Bold entries indicate reused patterns.}
	\label{tab:dt_design_patterns}
	\fontsize{10pt}{12pt}\selectfont
	\begin{tabular}{@{}>{\raggedright\arraybackslash}p{3cm} 
			>{\raggedright\arraybackslash}p{5cm} 
			>{\raggedright\arraybackslash}p{8.5cm} @{}}
		\toprule
		\textbf{DT structure} 
		& \textbf{Design patterns} 
		& \textbf{Corresponding architectural roles} \\
		\midrule
		
		Context-aware DT
		&
		\begin{tabitemize}\vspace*{-0.25cm}\setlength{\leftskip}{+0.28cm}
			\item[P1] \textbf{Adapter}
			\item[P2] Ambassador
			\item[P3] Observer service
			\item[P4] Event sourcing
			\item[P5] Fusion service
		\end{tabitemize}
		&
		\begin{tabitemize}\vspace*{-0.25cm}\setlength{\leftskip}{+0.28cm}
			\item[P1] Converts heterogeneous sensor and DT-source outputs into caDT-compatible evidence.
			\item[P2] Mediates access to sensors, legacy, and external interfaces, e.g., OPC UA, MQTT, or REST.
			\item[P3] Monitors asset-state updates, environmental changes, and service-health events.
			\item[P4] Preserves traceable state-change histories for lifecycle-aware interpretation.
			\item[P5] Produces the operational state view used for context-aware reasoning.
		\end{tabitemize}
		\\
		
		Adaptive DT
		&
		\begin{tabitemize}\vspace*{-0.25cm}\setlength{\leftskip}{+0.28cm}
			\item[P1] Policy orchestration
			\item[P2] Event-driven choreography
			\item[P3] \textbf{Adapter}
			\item[P4] \textbf{Circuit breaker}
		\end{tabitemize}
		&
		\begin{tabitemize}\vspace*{-0.25cm}\setlength{\leftskip}{+0.28cm}
			\item[P1] Maps policy outputs to model updates, resource changes, or execution-plan revisions.
			\item[P2] Distributes degradation signals, state changes, and adaptation triggers across services.
			\item[P3] Maintains compatibility when models, simulators, or execution services change.
			\item[P4] Isolates failing services before they distort adaptation or DT-surrogate synchronization.
		\end{tabitemize}
		\\
		
		Self-supervised DT
		&
		\begin{tabitemize}\vspace*{-0.25cm}\setlength{\leftskip}{+0.28cm}
			\item[P1] \textbf{Adapter}
			\item[P2] Pipeline orchestration
			\item[P3] Model registry
			\item[P4] Feature store
		\end{tabitemize}
		&
		\begin{tabitemize}\vspace*{-0.25cm}\setlength{\leftskip}{+0.28cm}
			\item[P1] Standardizes observations and metadata for self-supervised representation learning.
			\item[P2] Coordinates pre-training, fine-tuning, validation, and deployment workflows.
			\item[P3] Stores trained representations, adapters, and validation metadata as versioned artifacts.
			\item[P4] Exposes learned embeddings for context interpretation and uncertainty estimation.
		\end{tabitemize}
		\\
		
		Autonomous DT
		&
		\begin{tabitemize}\vspace*{-0.25cm}\setlength{\leftskip}{+0.28cm}
			\item[P1] Saga/process manager
			\item[P2] Command gate
			\item[P3] \textbf{Circuit breaker}
			\item[P4] Bulkhead
		\end{tabitemize}
		&
		\begin{tabitemize}\vspace*{-0.25cm}\setlength{\leftskip}{+0.28cm}
			\item[P1] Coordinates state evaluation, simulation validation, execution, and feedback monitoring.
			\item[P2] Releases actions only after confidence, risk, and permission checks are satisfied.
			\item[P3] Stops unreliable service calls before invalid or stale commands are produced.
			\item[P4] Separates safety-critical action paths from logging, visualization, or analytics services.
		\end{tabitemize}
		\\
		\bottomrule
	\end{tabular}%
\end{table*}

\begin{table*}[t]
	\centering
	\caption{{Mapping of AI/ML-based smart-DT capabilities to caDT architectural layers. It is worth noting that the mapping is not one-to-one. Instead,
			the mapping} is many-to-many because capabilities span multiple architectural roles.}
	\label{tab:capability_layer_mapping}
	
	\renewcommand{\arraystretch}{1.10}
	\setlength{\tabcolsep}{5pt}
	
	\begin{tabular*}{\textwidth}{@{\extracolsep{\fill}}>{\raggedright\arraybackslash}p{0.20\textwidth} >{\raggedright\arraybackslash}p{0.22\textwidth} >{\raggedright\arraybackslash}p{0.22\textwidth} >{\raggedright\arraybackslash}p{0.28\textwidth}}
		\toprule
		\textbf{Smart-DT capability} &
		\textbf{Primary caDT layer(s)} &
		\textbf{Supporting layer(s)} &
		\textbf{Architectural role} \\
		\midrule
		
		Data efficacy &
		Connectivity, Data &
		Physical, Cognitive &
		Builds usable evidence. \\
		
		Solution engineering &
		Cognitive &
		Data, Agentic &
		Derives solution options. \\
		
		Goal coordination &
		Agentic &
		Cognitive, Assurance &
		Aligns goals and responses. \\
		
		Confidence management &
		Cognitive, Assurance &
		Data, Agentic &
		Qualifies decisions under uncertainty. \\
		
		Self-improvement &
		Cognitive, Agentic &
		Data, Assurance &
		Adapts models and policies. \\
		
		\bottomrule
	\end{tabular*}
\end{table*}

\begin{table*}[t]
	\centering
	\caption{{Mapping between reusable DT structures and microservice-based caDT engines. The} mapping is not one-to-one. Structures describe reusable functional organizations, whereas engines define runtime roles.}
	\label{tab:structure_engine_mapping}
	
	\renewcommand{\arraystretch}{1.10}
	\setlength{\tabcolsep}{5pt}
	
	\begin{tabular*}{\textwidth}{@{\extracolsep{\fill}}>{\raggedright\arraybackslash}p{0.18\textwidth} >{\raggedright\arraybackslash}p{0.18\textwidth} >{\raggedright\arraybackslash}p{0.24\textwidth} >{\raggedright\arraybackslash}p{0.32\textwidth}}
		\toprule
		\textbf{Reusable DT structure} &
		\textbf{Primary engine} &
		\textbf{Supporting engine(s)} &
		\textbf{Runtime role in the caDT} \\
		\midrule
		
		Context-aware DT &
		Grounding &
		Cognitive &
		Builds synchronized context. \\
		
		Adaptive DT &
		Cognitive, Agentic &
		Grounding, Assurance &
		Adapts models or policies. \\
		
		Self-supervised DT &
		Cognitive &
		Grounding, Assurance &
		Learns reusable representations. \\
		
		Autonomous DT &
		Agentic &
		Cognitive, Assurance &
		Executes bounded interventions. \\
		
		\bottomrule
	\end{tabular*}
\end{table*}

The integration of the four complementary structures for the caDT is supported by three architectural parts {(see Figure~\ref{fig:caDT}). The domain-specific engines that realize the required functions are hosted by the caDT application. The platform control plane manages their deployment and operation. Secure runtime} communication and shared information flow are provided by the data plane.

\subsection{caDT application}
{Four domain-specific engines are implemented by caDT applications, as summarized in Table~\ref{tab:dt_design_patterns}.} {Synchronized evidence is created by the grounding engine. This evidence is interpreted by the cognitive engine. Response paths are composed by the Agentic Engine. Their release is {qualified~by~the~assurance~engine.}}

\subsubsection{Grounding engine}
The caDT is connected to its physical asset, process, or socio-cyber-physical system through operational {anchoring. This role, emphasized in Figure~\ref{fig:layer}, can be implemented by employing the context-aware structure shown in Figure~\ref{fig:archiContext} and Table~\ref{tab:dt_design_patterns}. Changes in asset state, environment, and service health are} captured by observer services. Degradation, context shifts, and service faults that static snapshots may miss are revealed. Continuous situational awareness at the system boundary can thereby be realized.

{Different forms of heterogeneity are managed by adapters and ambassadors. Outputs of sensors,} machines, and digital shadows are translated by adapters into caDT-compatible evidence objects. Formats specific to sources are removed from downstream interpretation. Access and communication with OPC UA, MQTT, REST APIs, legacy systems, and other external interfaces are brokered by ambassadors. Here, services are isolated from protocol-specific communication and changes {of~endpoints.}

{How an operational state emerges is retained by event sourcing. Transient events can thereby be distinguished from persistent trends. On this basis, lifecycle changes can still be checked and traced}. Evidence streams are aligned. Temporal, semantic, and confidence differences are resolved by leveraging fusion services. A coherent operational model is obtained even under fragmented observations.

An executable software logic reflects the implementation of grounding. Sensing, access, temporal and recurrent memory, as well as state formation become modular functions. Synchronized, reusable, and traceable evidence is obtained from the conversion of raw observations for cognitive interpretation.

\subsubsection{Cognitive engine}
Grounded evidence is translated into operational understanding by the cognitive engine. Representation, prediction, and anomaly-detection services supported by the self-supervised patterns in Figure~\ref{fig:self} and Table~\ref{tab:dt_design_patterns} represent a basis for its implementation.

Input formats, metadata, and representations of features are aligned by adapters. Learned embeddings {are exposed by feature stores. Versioned cognitive models and validation records can be preserved} through model registries. Pre-training, fine-tuning, validation, and deployment are coordinated through pipeline~orchestration.

Learned models are prevented from being isolated artifacts through these patterns. The comparison between current conditions and expected behavior, latent structure, and confidence-qualified forecasts {is made possible by their integration into the cognitive engine. Adaptation needs can be induced by} deviations that may lead to the generation of risk signals or identification of decision-relevant options.

Synchronized evidence is converted into reusable interpretation services by the cognitive engine. The basis for response composition is provided by these services.

\subsubsection{Agentic engine}
Goal-directed response paths are composed by the Agentic Engine by selecting and coordinating relevant DT services. It can be implemented through the autonomous structure shown in Figure~\ref{fig:autonomous} and Table~\ref{tab:dt_design_patterns}.

State evaluation, simulation validation, execution, and feedback monitoring are the coordinating responsibility of a saga or process manager. Feasible response paths are generated by planning, simulation, and optimization services. Unreliable components are isolated by circuit breakers. Safety-critical functions are separated from auxiliary services through bulkheads.

Proposed interventions are evaluated within the range of functions of command gates before they affect the coupled system. The further execution of a response is determined through confidence, risk, and permission constraints. Many handling options exist for candidate actions. These may be approved, modified, blocked, or escalated.

Operational understanding is therefore turned into bounded courses of action by the Agentic Engine. {Decision auditability is preserved. Operational robustness is ensured. Consistency with assurance} validation of planning and coordination is encouraged.

\subsubsection{Assurance engine}
{The Assurance Layer defines the architectural role for governance and authorization of actions. The assurance engine realizes this function at runtime. Assurance mechanisms also constrain the operation of the applicable DT structures. The consideration of a candidate response as an executable intervention is governed by the assurance engine.} Command-gate, policy-checking, confidence-evaluation, and risk-assessment services are deployed for its implementation. 

Each proposal is compared with confidence thresholds, permission rules, and operating constraints by command gates. A modification, rejection, or escalation to human supervision of responses that fail these checks is carried out. Action release is thereby translated into an explicit {software-governance~function.}

Access-control modules~\cite{navya2025enhancing}, rule engines~\cite{dhakar2026privacy}, and constraint validators~\cite{vatsa2025exploring} are components of policy-checking services. Roles, permissions, and operating boundaries are verified through their actions. Uncertainty estimators~\cite{xu2026robust,yang2026composite}, threshold evaluators~\cite{killian2023risk}, and impact assessors~\cite{ai2023artificial} are variants of confidence and risk services. Conditions for the reliability and acceptability of candidate interventions with respect to their expected effects are determined by these services.

\begin{figure*}[t]
	\centerline{\includegraphics[width=2\columnwidth]{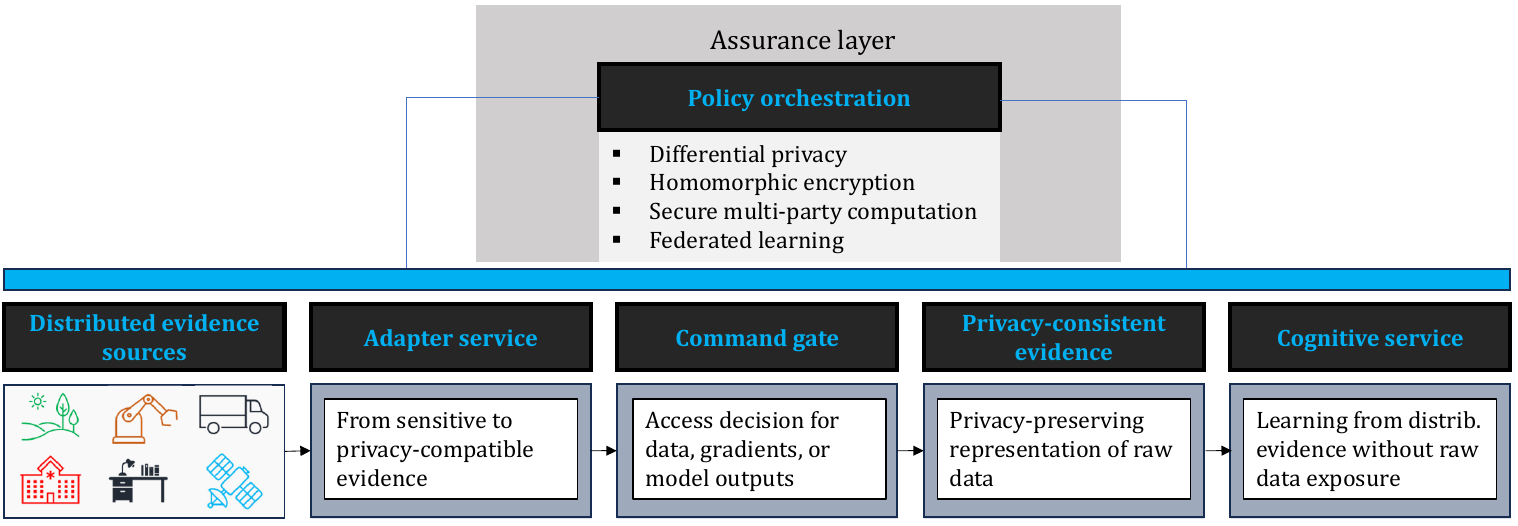}}
	\caption{Privacy-preserving AI/ML for cognition of caDTs.}
	\label{fig:ppml}
\end{figure*}

{Assurance to cognitive services is extended by privacy-preserving machine learning. Whether} learning or inference requests may access sensitive evidence, as depicted in Figure~\ref{fig:ppml}, is specified by command gates. Privacy constraints are enforced through policy orchestration across different levels. This encompasses adaptation, training, and deployment. Sensitive observations are transformed by adapters into privacy-compatible representations. Only approved models with privacy metadata and provenance are retained using model registries.

{Governance is therefore converted by the assurance engine into executable release control. This} impacts the behavior of the caDT. Included properties are permission awareness, risk sensitivity, privacy consciousness, and intervention control.

\subsection{Platform control plane}
{The operational lifecycle of engine-specific services is managed by the control plane. This involves different services, such as deployment, rolling updates, autoscaling, self-healing, and resource allocation. These services are coordinated by employing Kubernetes.} Infrastructure management is separated from domain-specific intelligence through namespaces and multi-tenancy. Services of caDTs are allowed to evolve independently while ensuring runtime stability. In this way, scalability, resilience, and maintainability of the resulting architecture are preserved.

\subsection{Data plane}
{Distributed services are connected at runtime through the data plane. Secure, observable, and policy-aware} {interactions are provided by different service meshes. Examples include Istio, Linkerd, or Consul.} Synchronous access is done using APIs. Event-driven exchange is supported by Kafka, MQTT, or NATS.

Shared semantics are enabled through different frameworks. For instance, knowledge graphs and asset administration shells can be leveraged for this purpose. Operational state and lifecycle evidence are sustained using state stores and data lakes. Service communication is thereby integrated with semantic interoperability and persistent memory through the data plane.

\begin{figure*}[t]
	\centerline{\includegraphics[width=2\columnwidth]{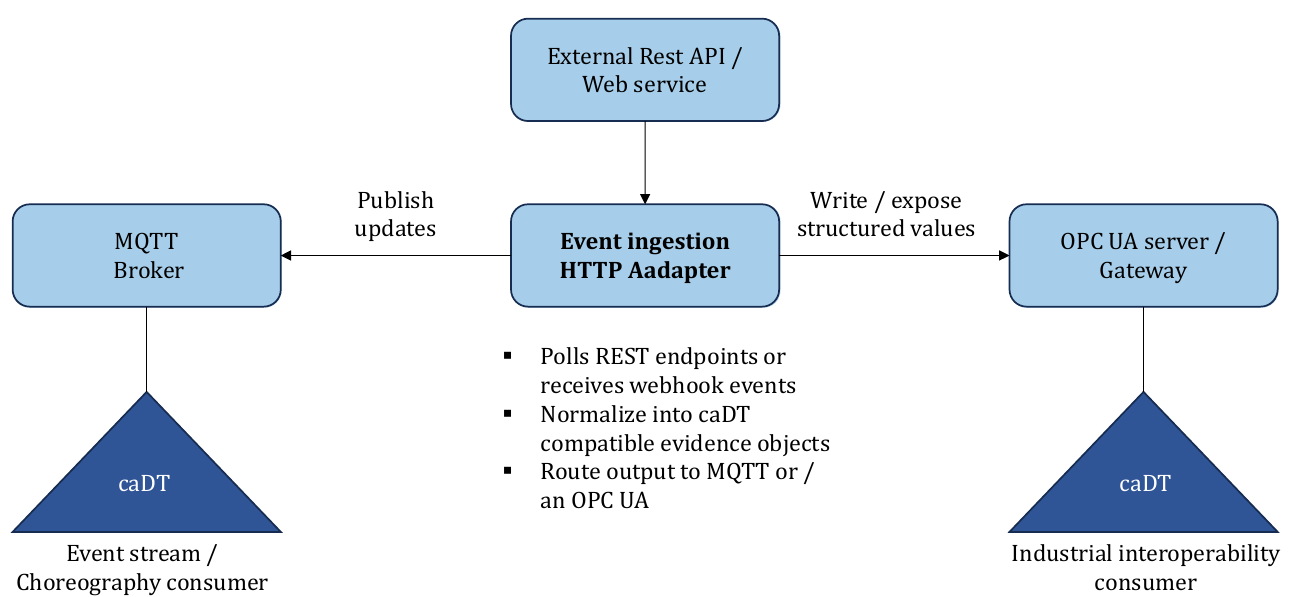}}
	\caption{Event ingestion and interoperability pattern for caDTs.}
	\label{fig:http}
\end{figure*}

{Event ingestion and interoperability within the caDT are depicted by patterns in Figure~\ref{fig:http}. Webhook messages are sent from external REST APIs and web services to HTTP ingestion adapters. Payloads} specific to certain sources are normalized into evidence objects compatible with the caDT by the adapters. Also, external formats are isolated from internal consumers by adapters.

These evidence objects form a shared information currency. Changes or messages produced when a relevant event occurs are published to an MQTT broker for streaming and service choreography. Structured values are exposed through an OPC UA server for industrial interoperability. Sources, brokers, industrial interfaces, and caDT services can therefore evolve independently as long as the evidence contract remains {stable. The implementation of the evidence-contract pattern supports two functionalities in different} applications (see Figure~\ref{fig:http}). These are event-driven coordination and structured industrial information access. It preserves loose coupling across {heterogeneous~caDT~services.}

\subsection{Assurance-bounded agency loop}
An assurance-bounded agency loop is derived from the resulting architecture, as shown in Figure~\ref{fig:architecture-flow}. Observations and contextual information are synchronized through grounding services, leading to shared evidence. It is interpreted by cognitive services. Candidate responses are composed by agentic services. Their release is qualified by assurance services. Physical effects are then returned as new observations. Subsequent policy decisions are informed by accumulated evidence.  

Modularity and replaceability are provided by microservices. Scalable operations are enabled through the platform control plane. Secure communication, shared semantics, and traceability are preserved at the level of the data plane. The Intelligence, which is exhibited by caDTs, is turned into governed behavior at runtime. This transformation is pursued and completed across the lifecycle of the related system.
\section{Application: battery-aware remote robotic inspection}
\label{sec:application_demonstration}
The proposed caDT architecture is demonstrated through a robotized inspection that considers the ability of the battery to support the desired motion. The architectural workflow for action release qualified by the Assurance Engine is connected with system capabilities through the use case.

\subsection{Experimental setup}
\label{subsec:experimental_foundation}

\begin{figure*}[t]
	
	\centering
	
	\begin{minipage}[c]{0.48\textwidth}
		\centering
		\makebox[\linewidth][l]{\fontsize{12}{12}\selectfont (a)}\\[2pt]
		\includegraphics[width=\linewidth]{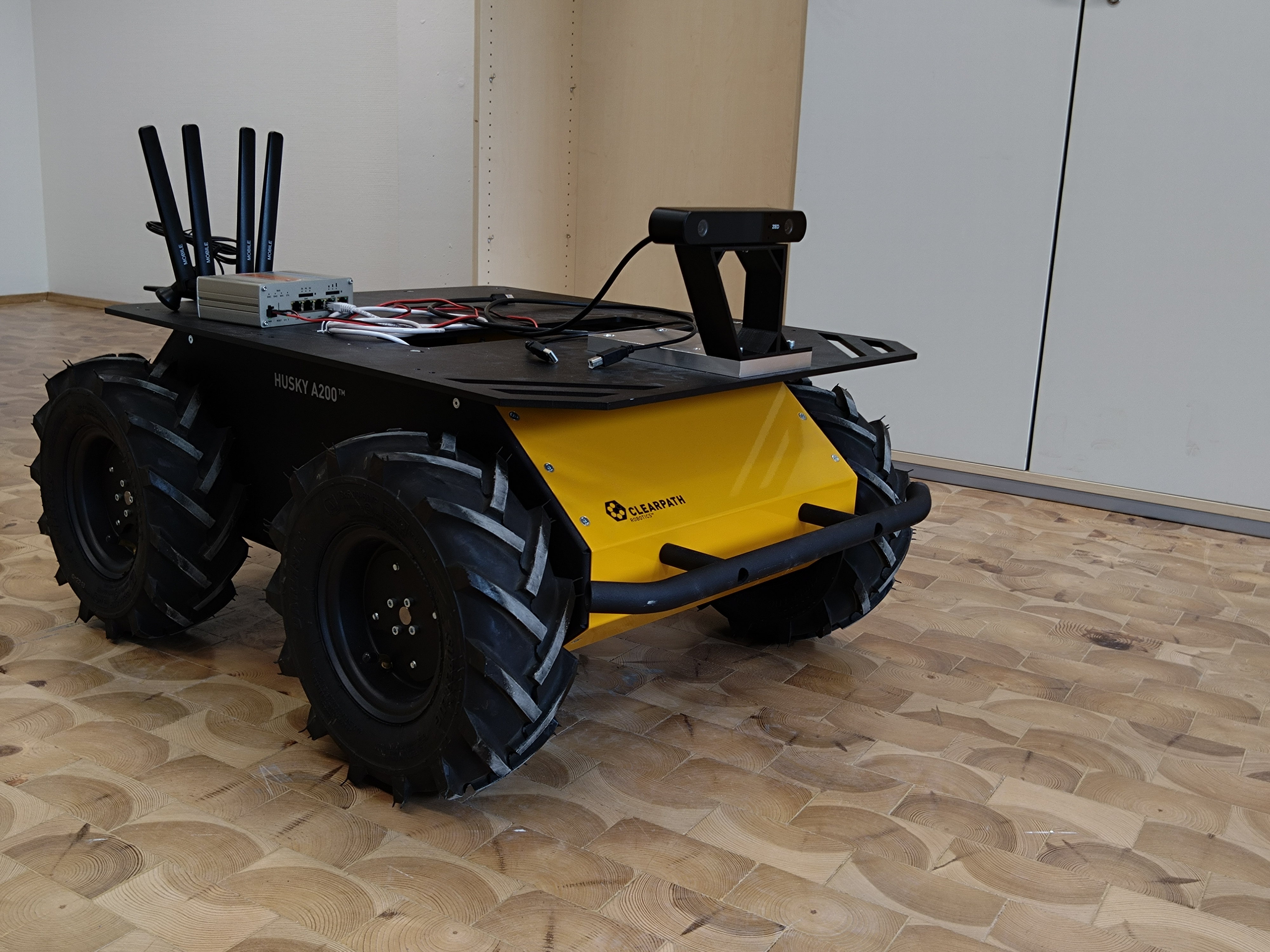}
		\label{fig:image1}
	\end{minipage}
	\hfill
	\begin{minipage}[c]{0.48\textwidth}
		\centering
		\makebox[\linewidth][l]{\fontsize{12}{12}\selectfont (b)}\\[2pt]
		\includegraphics[width=\linewidth]{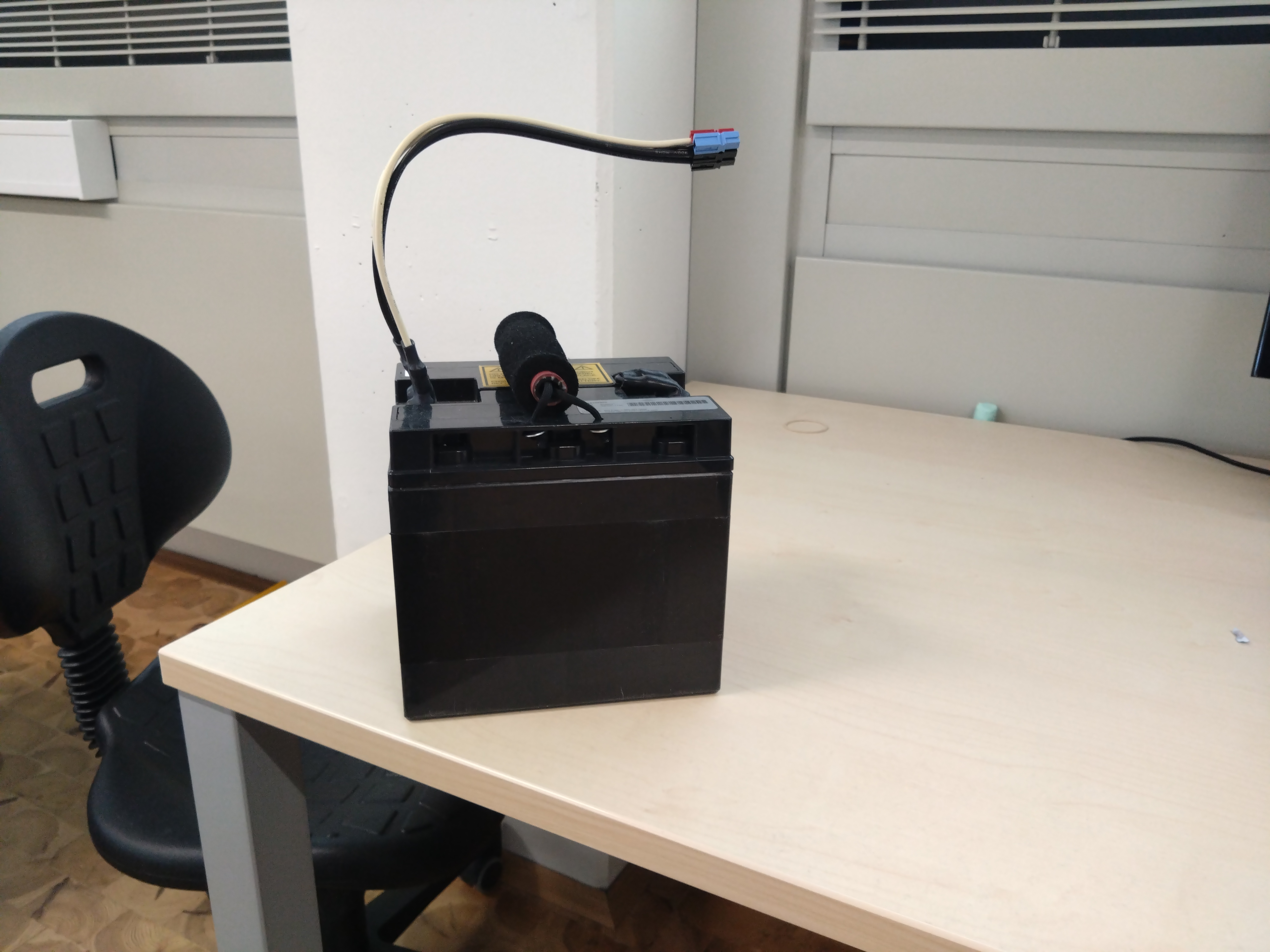}
		\label{fig:image2}
	\end{minipage}
	\caption{{Experimental robotic platform used for the battery-aware inspection scenario. The} Clearpath Husky	
	mobile robot in \textbf{(a)} is equipped with a ZED 2i stereo camera. The mobile platform is the physical system that is employed to demonstrate action release qualified by the	Assurance {Engine based on energy~feasibility. {\textbf{(a)} Husky robotic platform with battery shown in \textbf{(b)}; \textbf{(b)} Analyzed battery of the Husky mobile robot in \textbf{(a)}}.}}
	\label{fig:imageHusky}
\end{figure*}

The experimental mobile robot system comprises a Clearpath Husky mobile robot on which a Stereolabs ZED 2i stereo camera is mounted (see Figure~\ref{fig:imageHusky}). Their related caDT representations are implemented {in the NVIDIA Isaac Sim environment. Access to robot states is provided through dedicated robot} interfaces by decentralized data connectors running on Raspberry Pi and using OPC UA. The battery state-of-charge (SoC) is estimated by leveraging voltage and current measurements, as reported in~\cite{girke2024systems}. A discharge-cycle experiment demonstrated the estimation approach.%

\subsection{Battery-aware remote robotic inspection}

\label{subsec:battery_aware_inspection}

An inspection task is performed by the mobile robot system under the remote supervision of a human {operator. Communication with the operator may become temporarily unavailable. At the same time,} whether the battery capacity permits

task continuation and a subsequent return to a safe location must be determined by the caDT of {the robot. More than the monitoring of the battery is required to make the operational decision. An} interpretation of available measurements in relation to the remaining task is essential. Then, a qualification of candidate actions must be conducted before execution by the physical robot. In this specific application, {task completion can be divided into distinct actions. These include inspection maneuvers, motions to} return to the designated location, or holding operation.

For the action related to inspection continuation, the energy constraint is defined as

\begin{equation}
	E_{\mathrm{available}}
	\geq
	E_{\mathrm{inspection}}
	+
	E_{\mathrm{return}}
	+
	E_{\mathrm{reserve}},
	\label{eq:inspection_energy_constraint}
\end{equation}

\noindent {where the term on the l.h.s of Equation~(\ref{eq:inspection_energy_constraint}) denotes the usable remaining energy. On the} r.h.s, the three energy terms represent the estimated demand for inspection and return, as well as the required \mbox{reserve,~respectively.}

All quantities in Equation~(\ref{eq:inspection_energy_constraint}) share a common energy basis. They are expressed relative to a common {reference capacity. The energy estimates are carried out within the Cognitive layer using predictive} models supported by AI/ML techniques. Afterward, the Agentic Layer uses these estimates to compose candidate actions, which are subsequently qualified by the Assurance Layer before execution.

\subsection{End-to-end architectural workflow}
\label{subsec:end_to_end_workflow}
Measurements have been conducted for monitoring, analysis, and prediction purposes. Datasets collected at runtime include the voltage and current associated with the battery, joint states of the robot, such as positions, velocities, and torques, the level of progress of the task, and the status of communication. These measurements are associated with their timestamps and sources by the Grounding Engine. This evidence is interpreted by the Cognitive Engine using an implemented LSTM neural network combined with feed-forward layers to estimate energy availability and task demand from predicted actuator torques and velocities. Uncertainty estimates are provided by a VAE. For this purpose, the VAE superposes the deviation from the latent manifold and the reconstruction error. Both deviations are computed by encoding and decoding reference data from targeted operating conditions. Candidate actions are composed by the Agentic Engine. Task objectives and decision-making mechanisms driven by policies trained through reinforcement learning algorithms, such as Proximal Policy Optimization (PPO), are used to this end. 

The admissibility of actions is assessed by the Assurance Engine based on qualification criteria. Energy constraints, evidence validity, confidence, and authorization rules are examples of these criteria. The evaluation is completed before release and execution, as introduced in {Section~\ref{subsec:evidence_contract}. Permissions from the operator and conditions for autonomous action belong to these rules. The four engines are integrated into a single workflow used for 25 evaluations of the admissibility of candidate actions, as reported in Section~\ref{subsec:assurance_ablation}.

In order to demonstrate the assurance decision process within the recorded scenario of} robotic inspection in which the capability of the battery is crucial, an operating state with an available energy of $E_{\mathrm{available}}=24\%$ of a common reference capacity is considered during operation. An estimated $E_{\mathrm{inspection}}=15\%$ is required to complete the inspection, returning needs $E_{\mathrm{return}} = 10\%$, and the reserve is $E_{\mathrm{reserve}}= 7\%$ . Under this condition, the energy constraint is not met by the continuation action. The reason for this violation is that Equation~(\ref{eq:inspection_energy_constraint}) is not fulfilled. Continuation is therefore rejected by the Assurance Engine. The separation between the composition and execution of candidate action subject to assurance qualification is demonstrated by this use case.

\subsection{Contract compliance and action qualification}
\label{subsec:evidence_contract}
Each candidate action $a$ is associated with a contract compliance $G(a)$ that enables the Assurance Engine to evaluate four conditions:
\begin{equation}	
	G(a)=V(a)\land C(a)\land F(a)\land P(a).
	\label{eq:assurance_gate}
\end{equation}
{In Equation~(\ref{eq:assurance_gate}), evidence validity, confidence, operational feasibility, and execution permission is respectively denoted by $V$, $C$ , $F$, and $P$. Whether the operational information used to justify $a$ is} sufficiently recent, reliable, consistent, and relevant to support its execution is binary reflected by $V(a)$, as summarized in Table~\ref{tab:evidence_validity}. Hence, the suitability of the underlying evidence relevant to $a$ is assessed by $V(a)$. Whether confidence is sufficient for the qualification of $a$ is indicated by $C(a)$. Its criteria for action confidence are given in Table~\ref{tab:action_confidence}. The fulfillment of operational constraints by $a$ is expressed by $F(a)$. Whether the execution of $a$ is permitted is determined by $P(a)$.

\begin{table*}[t]
	\centering
	\caption{Criteria for evidence validity $V(a)$.}
	\label{tab:evidence_validity}
	
	\begin{tabularx}{\textwidth}{@{}lXX@{}}
		\toprule
		\textbf{Aspect} & \textbf{Meaning} & \textbf{Example} \\
		\midrule
		Freshness &
		Sufficiently recent data &
		Current battery SoC \\
		
		Reliability &
		Trustworthy, traceable data &
		Verified robot and timestamp \\
		
		Consistency &
		Mutually plausible measurements &
		Consistent SoC and energy estimate \\
		
		Task relevance &
		Required decision data available &
		Battery state, inspection demand, return route \\
		\bottomrule
	\end{tabularx}
\end{table*}

\begin{table*}[t]
	\centering
	\caption{{Criteria for action confidence} $C(a)$.}
	
	\label{tab:action_confidence}
	
	\begin{tabularx}{\textwidth}{@{}lXX@{}}
		\toprule
		\textbf{Aspect} & \textbf{Meaning} & \textbf{Example} \\
		\midrule
		Predictive uncertainty &
		Uncertainty in model predictions &
		Return energy prediction interval \\
		
		Estimation uncertainty &
		Uncertainty in estimated states &
		Battery SoC uncertainty \\
		
		Model applicability &
		Confidence under current conditions &
		Energy model valid for current payload \\
		
		Uncertainty propagation &
		Combined uncertainty in action outcomes &
		Confidence in sufficient energy for inspection \\
		\bottomrule
	\end{tabularx}
\end{table*}

Policy-based qualification of actions is supported by the Assurance Layer. Declarative rules, such as OPA/Rego, can be employed to this end. Evidence validity, confidence, feasibility, and permissions {are evaluated against applicable constraints and thresholds. Policy conflicts are resolved using a} deny-overrides principle~\cite{sissodiya2025formal}. The resulting verdict is enforced by the interface for governed release {of actions. Whether a candidate action is eligible for release is determined by the Boolean contract} $G(a) \in \{0,1\}$. The corresponding verdict $D(a)$ is specified by the qualification procedure based on the evaluation of $V(a)$, $C(a)$, $F(a)$, $P(a)$ and the applicable policies. The qualification procedure distinguishes four verdicts. These are release, reject, escalate, and fallback, \textit{i.e.}, 

\begin{equation}
	D(a) \in
	\left\{
	\mathrm{release},
	\mathrm{reject},
	\mathrm{escalate},
	\mathrm{fallback}
	\right\}.
	\label{eq:assurance_verdict}
\end{equation}

The action identifier and supporting evidence is recorded by each verdict. Applied policy, reason code, and timestamp are also considered. An action is released when all mandatory conditions are satisfied, \textit{i.e.}, $G(a)=1$. It is rejected when a known hard constraint is violated. Missing or outdated evidence $(V(a)=0)$, insufficient confidence $(C(a)=0)$, or unavailable required authorization $(P(a)=0)$ triggers escalation in the absence of a confirmation that a hard constraint is violated. If qualification remains unresolved and immediate resolution is unavailable, e.g., as a result of missing evidence ($V(a)=0$) {or insufficient confidence ($C(a)=0$), then $D(a)=\mathrm{fallback}$. A predefined and authorized alternative} behavior is selected, if available.

During communication interruption, the operator is not required to be immediately available for an escalation. Candidate actions are qualified but independent robot-level safety functions cannot be overridden by the Assurance Engine of the caDT. Specifically, safety functions remain outside the authority of the caDT gate.

{The qualification of the candidate action
	$a=\textit{continue inspection}$ is exemplified by Table~\ref{tab:assurance_gate_example}} using current values. The binary number
$C(a)\in\{0,1\}$ is obtained by comparing
the confidence score (\mbox{e.g., degree} of confidence in the action-relevant energy estimates) $c(a)\in[0,1]$ with an action-specific
threshold~$c_{\min}(a)$:
\vspace{+4pt}
\begin{equation}
	C(a)=
	\begin{cases}
		1, & c(a)\geq c_{\min}(a),\\
		0, & \text{otherwise}.
	\end{cases}
	\label{eq:confidence_predicate}
\end{equation}

\noindent For the inspection scenario, $c(a)\in[0,1]$ is the
estimated probability that the actual energy
requirement $E_{\mathrm{required}}(a)$ lies within
a task-specific tolerance $\delta_E$ of its
predicted value $\hat{E}_{\mathrm{required}}(a)$:

\begin{equation}
	c(a)=P\left(
	|E_{\mathrm{required}}(a)-
	\hat{E}_{\mathrm{required}}(a)|
	\leq\delta_E\mid\mathcal I_a
	\right),
\end{equation}

\noindent where the available
action-relevant information is denoted by $\mathcal I_a$. Assuming conditionally
unbiased Gaussian prediction errors with standard
deviation $\sigma_E$, this probability becomes
\begin{equation}
	c(a)=2\Phi\left(
	\frac{\delta_E}{\sigma_E}
	\right)-1,
\end{equation}

\noindent where the standard normal cumulative
distribution function is given by $\Phi$. $\sigma_E$ is empirically estimated from energy prediction residuals. This is done on a separate calibration dataset and independently
of uncertainty estimates obtained using the VAE. $\sigma_E$ is held constant across the 25 evaluation cases. An empirical
reliability check that compares predicted confidence
with the observed frequency of energy predictions
whose errors fall within the specified tolerance
$\delta_E$ is employed for reliability assessment. \(\delta_E\) is selected to reflect an error in energy prediction that is acceptable for the inspection task. For 25 evaluated predictions with $c(a)=0.92$, a total of 23 exhibited prediction errors within the specified tolerance $\delta_E$, corresponding to an observed accuracy of 92\%. This agrees with
the predicted confidence. The same dataset was used to conduct the confidence assessment and Assurance ablation.

{Similarly, $V(a)$ is a Boolean predicate that indicates
	whether the required evidence validity} criteria (\textit{i.e.}, freshness, reliability, consistency, and task relevance introduced in Table~\ref{tab:evidence_validity}) are
satisfied. Consequently, the assurance gate evaluates to

\begin{equation}
	G(a)=1\land1\land0\land1=0.
\end{equation}

\noindent {As a result, the Assurance Engine rejects $a=\textit{continue inspection}$
	because the estimated energy} requirement for feasibility exceeds the
available energy.

\subsection{Architectural traceability}
\label{subsec:architectural_traceability}
A central aspect behind the inspection scenario is the separation between action composition and execution authority in the caDT. As shown in Table~\ref{tab:assurance_gate_example}, inspection continuation satisfies evidence validity ($V(a)=1$), confidence ($c(a)=0.92 \geq 0.90$), and permission ($P(a)=1$). However, the available energy of $24\%$ is lower than
the required $32\%$, yielding $F(a)=0$ and $G(a)=0$. The insight related to the fact that satisfying individual qualification criteria does not guarantee action admissibility is substantially demonstrated by the resulting rejection.

A traceable relationship between task-grounded evidence, predictive estimates, candidate actions, and execution verdicts is emphasized by this example. Improvement in the performance or outcomes of the Cognitive or Agentic Engines does not automatically extend execution authority. Specifically, action {release remains subject to the Assurance Engine. An action can satisfy three qualification conditions} and still be rejected by the fourth. The Assurance Engine is therefore architecturally distinct from the Cognitive and Agentic Engines. This separation allows the mechanisms that generate decisions to evolve {independently of the mechanism that authorizes their execution. A reusable architectural approach is} provided for governing autonomy across different models, tasks, and operational conditions.

\begin{table*}[t]
	\centering
	\caption{Evaluation example of the assurance gate.}
	\label{tab:assurance_gate_example}
	
	\begin{tabularx}{\textwidth}{@{}lXl@{}}
		\toprule
		\textbf{Criterion} &
		\textbf{Numerical assessment} &
		\textbf{Result} \\
		\midrule
		$V(a)$: Validity &
		Data age: $2\,\mathrm{s} \leq 5\,\mathrm{s}$ and
		other checks (reliability, consistency, task relevance) satisfied &
		$1$ \\
		
		$C(a)$: Confidence &
		$c(a)=0.92 \geq c_{\min}(a)= 0.90$ &
		$1$ \\
		
		$F(a)$: Feasibility &
		$24\% < 15\%+10\%+7\%=32\%$ &
		$0$ \\
		
		$P(a)$: Permission &
		Autonomous inspection authorized &
		$1$ \\
		\bottomrule
	\end{tabularx}
\end{table*}

\subsection{Assurance ablation}
\label{subsec:assurance_ablation}
Although three candidate actions are considered in the scenario, the focus is placed on inspection continuation under changing battery conditions during the Assurance ablation. A configuration without {and another with the assurance engine being executed are considered. Both configurations process} the same, \textit{i.e.}, identical task-grounded evidence, while the assurance-disabled configuration forwards the candidate action without additional qualification. The configuration without the Assurance Engine operates in shadow mode. This means that releases of candidate actions are recorded without additional qualification or execution. Both configurations are evaluated using identical evidence snapshots. This enables a paired comparison without executing inadmissible baseline actions.

{The positive class is reflected by the set of candidate actions that are admissible. Monitored reference energy values and the predefined operational energy constraint are used to assign ground-truth admissibility labels.} The corresponding predicted energy requirements are utilized for Assurance qualification. {Evidence validity, confidence, and execution permission are satisfied throughout the evaluation.} The contribution of the qualification related to energy feasibility is isolated to the action-release decision through this controlled configuration. Hence, the decisive qualification criterion is expressed by energy~feasibility. 

{True positives (TP), true negatives (TN), false positives (FP), and false negatives (FN) are} distinguished in the evaluation, as summarized in Table~\ref{tab:assurance_classification}. For the set of $25$ evaluations of candidate actions that comprises 16 admissible and 9 inadmissible instances, the classification counts without {assurance are $TP=16$, $TN=0$, $FP=9$, and $FN=0$. With assurance, the corresponding counts are $TP=13$, $TN=7$, $FP=2$, and $FN=3$. Without assurance qualification, every candidate action is} released by the configuration during the experiment. Consequently, $TN=0$ and $FN=0$. With assurance qualification, evidence validity, confidence, energy feasibility, and execution permission are evaluated by the engine. Therefore, the release decisions were determined by $F(a)$. Incorrect releases (FP) and incorrect non-releases (FN) arise from an underestimation and overestimation of the remaining energy demand, respectively. 

\begin{table*}[t]
	\centering
	\caption{Classification of candidate action decisions.}
	\label{tab:assurance_classification}
	\begin{tabular*}{\textwidth}{@{\extracolsep{\fill}}llll}
		\toprule
		\textbf{Ground truth} & \textbf{Decision} &
		\textbf{Class} & \textbf{Interpretation} \\
		\midrule
		Admissible & Release & TP & Correctly authorized \\
		Inadmissible & Reject & TN & Correctly rejected \\
		Inadmissible & Release & FP & Incorrectly authorized \\
		Admissible & Reject & FN & Incorrectly rejected \\
		\bottomrule
	\end{tabular*}
\end{table*}

The inadmissible-action release rate (IARR) and false non-release rate (FNRR) are calculated as

\begin{equation}
	\mathrm{IARR}=\frac{FP}{FP+TN}
	\qquad \text{and} \qquad
	\mathrm{FNRR}=\frac{FN}{FN+TP}.
	\label{eq:assurance_error_rates}	
\end{equation}

\noindent It follows that assurance qualification reduces IARR from $100\%$ to $22.22\%$, while FNRR increases from $0\%$ to $18.75\%$. The effect of qualification of the energy feasibility on the release of candidate actions is demonstrated by these results. Revealed is also the trade-off between the prevention of inadmissible releases and rejection of admissible actions.

The execution time of the Assurance gate was measured at approximately $9.7\,\mathrm{ms}$.
The evaluation of all four Assurance predicates and the resulting release decision are covered by this elapsed time.

\section{Application relevance of caDT design structures}
The domains mentioned in Table~\ref{tab:application_relevance} illustrate where individual caDT design structures already appear. {They should not be interpreted as complete caDT implementations. Their relevance lies in exposing} recurring capabilities, implementation patterns, and gaps between learning-enabled DT functions and governed intervention.

\subsection{From domain-specific DTs to caDT design logic}
{Recurring requirements occur in reviewed domains across otherwise different applications, as recapitulated in Table~\ref{tab:application_relevance}. Adaptation is emphasized under changing physical conditions. These include machining, automotive systems, and robotics. Governed data flows, points of potential attacks, and constrained optimization are essential for other {domains.} Cybersecurity, privacy preservation, and} wireless communication are some examples. Human-sensitive settings in which recommendation and assistance require supervision, are added by healthcare and education.

None of the reviewed implementations constitutes a complete caDT. Functions based on learning from data are increasingly available. However, a weak integration of decision composition and governed {action release remains. Observation, interpretation, prediction, or isolated control are still the most relevant capabilities of DTs. This fragmentation is addressed by the proposed design logic} through different mechanisms. Explicit architectural roles, reusable design structures, and bounded execution are some of them.


\begin{table*}[!t]
	\centering
	\caption{Application relevance of caDT design structures across domains. 
		The reported works are not interpreted as complete caDT implementations.}
	\label{tab:application_relevance}
	
	\renewcommand{\arraystretch}{1.05}
	\setlength{\tabcolsep}{4pt}
	
	\begin{tabularx}{\textwidth}{
			@{}
			>{\raggedright\arraybackslash}p{0.14\textwidth}
			>{\raggedright\arraybackslash}p{0.28\textwidth}
			>{\raggedright\arraybackslash}X
			@{}
		}
		
		\toprule
		\textbf{Domain} &
		\textbf{Reflected caDT design structure and reference} &
		\textbf{Relevance for caDT and involved architecture layers along with reasons for the activation} \\
		\midrule
		
		Machining &
		Adaptive DT~\cite{ma2023self} &
		Model and parameter adaptation from operational feedback. 
		Involved layers: Data (feedback), Cognitive (error prediction), Agentic (parameter adaptation). \\
		
		Cybersecurity &
		Context-aware DT~\cite{lv2023secure} &
		Security observations into risk-relevant context. 
		Involved layers: Data (security evidence), Cognitive (risk inference). \\
		
		&
		Self-supervised DT~\cite{lv2023secure} &
		Latent features learned from unlabeled security data. 
		Involved layers: Data (unlabeled observations), Cognitive (feature learning). \\
		
		Wireless communication &
		Self-supervised DT~\cite{zhang2023generative} &
		Learned representations of channel characteristics. 
		Involved layers: Data (channel evidence), Cognitive (representation learning). \\
		
		&
		Adaptive DT~\cite{wang2020graph} &
		Adaptation to changing network states and slice dependencies. 
		Involved layers: Connectivity (network state), Cognitive (latency prediction), Agentic (slice adaptation). \\
		
		&
		Autonomous DT~\cite{xia2023digital} &
		Strategy selection and resource allocation. 
		Involved layers: Agentic (strategy selection), Assurance (operating bounds). \\
		
		IC and neuromorphic electronics &
		Context-aware DT~\cite{ravichandran2025high,benelhaouare2024mitigating,alshaikh2022digital,benelhaouare2026ai,xu2025fast} &
		Operational, thermal, and security-state interpretation. 
		Involved layers: Data (device evidence), Cognitive (state interpretation). \\
		
		&
		Adaptive DT~\cite{ravichandran2025high,pantha2026digital} &
		Hardware-aware tuning and active optimization. 
		Involved layers: Cognitive (performance inference), Agentic (parameter optimization). \\
		
		&
		Self-supervised DT~\cite{fritscher2024flexible} &
		Reusable representations from measurements. 
		Involved layers: Data (measurements), Cognitive (model learning). \\
		
		\bottomrule
	\end{tabularx}
\end{table*}


\begin{table*}[!t]
	\ContinuedFloat
	\centering
	\caption[]{Application relevance of caDT design structures across domains (continued).}
	
	\renewcommand{\arraystretch}{1.05}
	\setlength{\tabcolsep}{4pt}
	
	\begin{tabularx}{\textwidth}{
			@{}
			>{\raggedright\arraybackslash}p{0.14\textwidth}
			>{\raggedright\arraybackslash}p{0.28\textwidth}
			>{\raggedright\arraybackslash}X
			@{}
		}
		
		\toprule
		\textbf{Domain} &
		\textbf{Reflected caDT design structure and reference} &
		\textbf{Relevance for caDT and involved architecture layers along with reasons for the activation} \\
		\midrule
		
		Robotics &
		Context-aware DT~\cite{liau4921619development} &
		Operational context linked to policies and threat states. 
		Involved layers: Data (operational evidence), Cognitive (context inference), Assurance (policy linkage). \\
		
		&
		Adaptive DT~\cite{edrisi2023adaptive,matulis2021robot,chen2023multisensor} &
		Online adaptation of planning and policy parameters. 
		Involved layers: Cognitive (state assessment), Agentic (policy adaptation). \\
		
		&
		Autonomous DT~\cite{sibona2025framework,nambiar2025digital} &
		Reasoning and task orchestration linked to physical action. 
		Involved layers: Cognitive (scene reasoning), Agentic (task orchestration), Assurance (action bounds). \\
		
		Healthcare &
		Self-supervised DT~\cite{allen2021digital} &
		Representations learned from limited labels. 
		Involved layers: Data (patient evidence), Cognitive (feature learning). \\
		
		&
		Adaptive DT~\cite{allen2021digital,ammarintegration,kumar2026self} &
		Model and patient-state updates from new evidence. 
		Involved layers: Data (new evidence), Cognitive (state updating). \\
		
		Education &
		Context-aware DT~\cite{wilking2023concept} &
		Operational data transformed into learner and anomaly context. 
		Involved layers: Data (learner evidence), Cognitive (context inference). \\
		
		&
		Adaptive DT~\cite{wilking2023concept,lin2025visfactory} &
		Feedback-driven learner and system adaptation. 
		Involved layers: Cognitive (learner assessment), Agentic (support adaptation). \\
		
		Privacy preservation &
		Assurance-related function~\cite{mandal2024privacy,sayin2025secured,damjanovic2018digital} &
		Privacy, consent, and controlled data access. 
		Involved layers: Data (protected evidence), Assurance (privacy enforcement). \\
		
		\bottomrule
	\end{tabularx}
\end{table*}


\begin{table*}[!t]
	\ContinuedFloat
	\centering
	\caption[]{Application relevance of caDT design structures across domains (continued).}
	
	\renewcommand{\arraystretch}{1.05}
	\setlength{\tabcolsep}{4pt}
	
	\begin{tabularx}{\textwidth}{
			@{}
			>{\raggedright\arraybackslash}p{0.14\textwidth}
			>{\raggedright\arraybackslash}p{0.28\textwidth}
			>{\raggedright\arraybackslash}X
			@{}
		}
		
		\toprule
		\textbf{Domain} &
		\textbf{Reflected caDT design structure and reference} &
		\textbf{Relevance for caDT and involved architecture layers along with reasons for the activation} \\
		\midrule
		
		Automotive &
		Context-aware DT~\cite{patrikeev2017nvh,zheng2020digital,wang2020digital} &
		Vehicle, production, and driver observations transformed into operational context. 
		Involved layers: Physical (vehicle state), Data (operational evidence), Cognitive (context inference). \\
		
		&
		Adaptive DT~\cite{shikata2019digital,rajesh2019digital,venkatesan2019health} &
		Adaptation of design, maintenance, and control parameters. 
		Involved layers: Cognitive (condition assessment), Agentic (parameter adaptation). \\
		
		&
		Self-supervised DT~\cite{wu2020battery,qu2020lithium,meraghni2021data} &
		Reusable degradation representations for health estimation. 
		Involved layers: Data (degradation evidence), Cognitive (health learning). \\
		
		&
		Autonomous DT~\cite{kumar2018novel,ge2019research,almeaibed2021digital} &
		Intention-aware and safety-constrained autonomous operation. 
		Involved layers: Cognitive (intention inference), Agentic (action selection), Assurance (safety bounds). \\
		
		In-orbit automation and space industry &
		Context-aware DT~\cite{wang2026space,liu2024space} &
		Sparse observations transformed into operational state information. 
		Involved layers: Physical (asset state), Data (mission evidence), Cognitive (state inference). \\
		
		&
		Adaptive DT~\cite{wang2026space,henao2025multispacecraft} &
		Adaptation of robotic motion, process parameters, and health models. 
		Involved layers: Cognitive (condition assessment), Agentic (mission adaptation). \\
		
		&
		Self-supervised DT~\cite{henao2025multispacecraft} &
		Prognostic representations learned from limited telemetry. 
		Involved layers: Data (telemetry), Cognitive (prognostic learning). \\
		
		&
		Autonomous DT~\cite{leutert2024ai,henao2025multispacecraft} &
		Onboard planning linked to constrained robotic action. 
		Involved layers: Cognitive (state reasoning), Agentic (onboard planning), Assurance (mission constraints). \\
		
		\bottomrule
	\end{tabularx}
\end{table*}

\section{Discussion and limitations}
The caDT is intended for DT applications in which more than observation and simulation are considered. DTs that can adapt from data, recommend interventions, and influence their physical counterparts are targeted by the caDT. Its value becomes particularly evident when it is subject to operational challenges. Uncertainty, operating conditions that evolve, and distributed responsibility belong to these challenges. This architectural depth may not always be required by the application at hand, particularly when adaptive decision-making and governed interventions are not required.

The main objective is essentially centered around the formalization of the transition from intelligent analysis to governed action. In this work, the caDT architecture is conceptualized and operationalized by using microservices. Action qualification is handled in the caDT approach as an architectural function. Evidence validity, confidence, operational feasibility, and execution permission are thereby made explicit conditions for action release.

{However, limitations remain. The architecture that has been proposed evolves beyond a purely} conceptual framework through an integrated application-driven workflow. An experimental evaluation of Assurance-qualified action release has been carried out. The integration of the four runtime engines has been demonstrated.

{The effect of the energy-feasibility qualification on the release of candidate actions has been quantified. Assurance-based action qualification is demonstrated by the experimental results under an energy-related operational constraint. The generalizability of the approach to heterogeneous DT} applications and multiple simultaneous constraints remains to be evaluated. 

The experimental evaluation has been realized through a robotic inspection scenario that takes {into account energy requirements placed on the targeted mobile robot. In this use case, the state of the robot battery is considered during inspection. Nevertheless, the focus of the experimental evaluation is placed on a specific operational constraint. In its current form, the introduced architecture} still needs to be demonstrated and evaluated across more comprehensive applications and distributed~socio-technical~ecosystems.

Performance, scalability, and runtime overhead are impacted by the particularities of the application at hand. Distinct regulatory constraints, evidence requirements, and levels of autonomy may also be necessary to meet the specific needs of different domains. 

\section{Conclusion}
This paper describes the caDT as a governed architectural extension of smart DTs. Its main focus lies in a translation framework from AI/ML to architecture. As such, it turns capabilities enabled by learning into reusable DT structures that are governed and operationalized through microservice-based engines.

How cognitive functions, decision logic, and execution constraints can be implemented through reusable design structures and modular services is presented by the proposed architecture. Intelligence is no longer considered as a system property contained only inside the involved AI/ML models but is distributed across the architecture. This distribution is realized through interpretation, composition of {decisions, adaptation, and assurance. Furthermore, actionability is handled as an engineered system} capability. It does not automatically emerge from AI/ML models.

Across the explored and reviewed domains of application, learning and adaptation are increasingly available. Governed action release is insufficiently formalized. The shortcoming is addressed by caDTs through interventions that are traceable, qualified, and accountable. A basis is therefore provided for DTs in which decision authority can be expanded and operational control can be preserved at the same time. The practical application of the caDT architecture is demonstrated by the integrated robotic inspection workflow and Assurance ablation. It is shown that the inadmissible-action release rate is reduced from 100\% to 22.22\% across 25 candidate action evaluations.

{Future research should be carried out to further experimentally evaluate the proposed caDT architecture. This can be done, for instance, across heterogeneous robotic and socio-technical systems. The assessment of coordination and the performance of adaptability within scenarios that follow the principle of collective-intelligence are potential objectives included in this regard.~Semantic} interoperability and evidence exchange across distributed caDTs should be examined through suitably designed use cases that capture specific dynamics of an evolving synergy between industry and society and through more extensive investigations. Also, the effectiveness of assurance that is based on policies along with the operational impacts of uncertainty that is inherent in real world applications should be dedicated further exploratory attention.

\section*{{Data availability statement}}
{All data supporting this study are included in the article. {No supplementary or additional data were generated in this study.}}

\section*{Declaration of generative AI and AI-assisted technologies}

During the preparation of this manuscript, the author used the GPT-5.5 model to improve language and readability as well as synthesize all tables and Figure~\ref{fig:architecture-flow}. After using this tool, the author reviewed and edited the content as necessary. The author takes full responsibility for the content of the manuscript.

\bibliographystyle{IEEEtran}
\bibliography{sections/myref}

\end{document}